\documentclass{article}

\PassOptionsToPackage{numbers, compress}{natbib}

\usepackage[preprint]{neurips_2025}

\usepackage[utf8]{inputenc} 
\usepackage[T1]{fontenc}    
\usepackage{hyperref}       
\usepackage{url}            
\usepackage{booktabs}       
\usepackage{nicefrac}       
\usepackage{microtype}      
\usepackage{xcolor}         

\usepackage{multirow}
\usepackage{makecell}
\usepackage{enumitem}
\usepackage{caption}
\usepackage{bm}
\usepackage{bbm}

\usepackage{algorithm}
\usepackage{algorithmic}

\usepackage{amsmath}
\usepackage{amssymb}
\usepackage{mathtools}
\usepackage{amsthm}

\theoremstyle{plain}
\newtheorem{theorem}{Theorem}[section]

\newtheorem{lemma}[theorem]{Lemma}
\newtheorem{corollary}[theorem]{Corollary}
\theoremstyle{definition}
\newtheorem{definition}[theorem]{Definition}
\newtheorem{assumption}[theorem]{Assumption}
\theoremstyle{remark}
\newtheorem{remark}[theorem]{Remark}
\newtheorem{example}[theorem]{Example}

\usepackage{tikz}
\usetikzlibrary{shapes,arrows,trees,positioning,calc,automata,shadows.blur,decorations.pathreplacing,patterns,math}

\definecolor{red}{HTML}{CC241D}
\definecolor{green}{HTML}{98BE62}
\definecolor{darkgreen}{HTML}{2E6F40}
\definecolor{pink}{HTML}{FF6C6B}
\definecolor{purple}{HTML}{8f3f71}
\definecolor{plum}{HTML}{843179}
\definecolor{gray}{HTML}{5B6268}
\definecolor{blue2}{HTML}{3071DB}
\definecolor{true}{HTML}{00EBEB}
\definecolor{false}{HTML}{EBEB00}
\definecolor{uncertain}{HTML}{EB00EB}

\definecolor{MITRed}{HTML}{8C212E}
\definecolor{MITSilverGray}{HTML}{91907F}
\definecolor{MITBrightRed}{HTML}{FF2830}
\definecolor{MITBlack}{HTML}{282828}
\definecolor{MITWhite}{HTML}{FBF1C7}

\DeclareMathOperator*{\argmax}{arg\,max}
\DeclareMathOperator*{\argmin}{arg\,min}

\newcommand{\mbb}[1]{\mathbb{#1}}
\newcommand{\mbf}[1]{\mathbf{#1}}
\newcommand{\mcl}[1]{\mathcal{#1}}
\newcommand{\mbbm}[1]{\mathbbm{#1}}

\newcommand{\bz}{\mathbf{z}}
\newcommand{\bx}{\mathbf{x}}
\newcommand{\by}{\mathbf{y}}
\newcommand{\bfu}{\mathbf{f}}

\newcommand{\esti}[1]{\hat{\pi}^{(#1)}}

\newcommand{\ucb}{{\tiny{\text{CB}}}}
\newcommand{\ei}{{\tiny{\text{EI}}}}

\newcommand{\estitrue}[1]{\pi^{(#1)}}
\newcommand{\estifalse}[1]{\pi^{(\neg #1)}}

\newcommand{\predip}{{\bf{P}}}
\newcommand{\prediq}{{\bf{Q}}}

\newcommand{\predilt}{{\bf{\text{LT}}}}
\newcommand{\predilta}{{\bf{\text{LESS}}}}

\newcommand{\predisucc}{{\bf{\text{DO}}}}

\newcommand{\predipar}{{\bf{\text{PA}}}}

\newcommand{\predisubset}{{\bf{\text{SB}}}}
\newcommand{\predisupset}{{\bf{\text{SP}}}}

\newcommand{\predieq}{{\bf{\text{EQ}}}}

\newcommand{\prediclass}{{\bf{\text{CLASS}}}}
\newcommand{\prediacc}{{\bf{\text{ACC}}}}

\newcommand{\optimeasuremin}[1]{\rho^{(\min\{#1, \neg #1\})}}
\newcommand{\optimeasuretrue}[1]{\rho^{(\neg #1)}}
\newcommand{\optimeasurefalse}[1]{\rho^{(#1)}}
\newcommand{\blockpredi}[1]{{\bf{B}}^{[#1]}}
\newcommand{\respredi}[1]{{#1}_{\mathrm{re}}}

\newcommand{\estipar}{\hat{\mathcal{P}}^*}

\renewcommand{\ucb}{{\tiny{\text{UCB}}}}

\newcommand{\tsub}[1]{\textsubscript{#1}}

\title{Optimistic Predicate Logic:\\Rethinking Multi-Objective Bayesian Optimization}

\author{%
  Quoc Phong Nguyen\thanks{Part of this work was carried out while Quoc Phong Nguyen was at MIT's Laboratory for Information \& Decision Systems (LIDS).}\\
  A2I2\\
  Deakin University\\
  Australia\\
  \texttt{qphongmp@gmail.com}
  \And
  Sunil Gupta\\
  A2I2\\
  Deakin University\\
  Australia\\
  \texttt{sunil.gupta@deakin.edu.au}
  \And
  Bryan Kian Hsiang Low\\
  School of Computing\\
  National University of Singapore\\
  Singapore\\
  \texttt{lowkh@comp.nus.edu.sg}
  \And
  Patrick Jaillet\\
  Laboratory for Information \& Decision Systems\\
  Massachusetts Institute of Technology\\
  Cambridge, MA, USA\\
  \texttt{jaillet@mit.edu}
  \And
  Svetha Venkatesh\\
  A2I2\\
  Deakin University\\
  Australia\\
  \texttt{svetha.venkatesh@deakin.edu.au}
}

\begin{document}

\maketitle

\begin{abstract}
We study \emph{multi-objective Bayesian optimization}~(MOBO) on finite domains with independent evaluation resources, so different objectives can be evaluated concurrently at different inputs. We introduce \emph{optimistic predicate logic}~(OPL) to express the correctness of a candidate Pareto set through pairwise objective comparisons. The \emph{verification yield}~(VY) tree propagates comparison scores to a root score and identifies a comparison to query. An availability mask restricts queries to objectives still available in the current batch. The confidence-bound variant, OPL-CB, certifies exact set recovery at a zero root score on the confidence event under a no-ties condition. The expected-improvement variant, OPL-EI, bounds the posterior probability of violating an individual comparison by at least a specified tolerance. For fixed Gaussian-process models under the no-ties condition, we use the first query of each nonempty batch to bound the cumulative OPL-CB root score. Its best-iterate value vanishes under an information-gain growth condition. We also derive a two-sided additive error for dominated selections and inadequate coverage. Across five benchmarks, the ranking of OPL-CB and OPL-EI by the reported coverage-based error varies across tasks.
\end{abstract}

\section{Introduction}
\label{sec:introduction}

Identifying a Pareto set requires deciding which candidate designs to evaluate when each evaluation is costly. If each objective has its own instrument or simulator, a round of measurements can use a different input for each objective. In a \emph{coupled} design, every objective is measured at the same input, even if some objective values there are already well estimated~\citep{binois2024}. We study the \emph{non-competitive decoupled} setting, in which independent resources can evaluate different inputs concurrently~\citep{daulton2023hypervolume}. We restrict attention to synchronous rounds and select at most one input per objective in each round.

In \emph{multi-objective Bayesian optimization}~(MOBO), \emph{Gaussian processes}~(GPs) can model the unknown objectives from noisy observations~\citep{rasmussen06}. Acquisition functions can prioritize expected hypervolume improvement~\citep{yang2019efficient,daulton2020differentiable}, information gain~\citep{hernandez2016predictive,belakaria2019max,suzuki2020multi,tu2022joint}, or measures derived from confidence boxes~\citep{zuluaga16,zuluaga2013active,inatsu2024bounding}. Scalarization methods optimize a scalar function of the objectives~\citep{zhang2020random}. Among decoupled methods, \citet{hernandez2016predictive} and \citet{suzuki2020multi} use information gain to select one objective at a time. The hypervolume knowledge gradient averages over possible future observations to estimate changes in the hypervolume utility of posterior recommendations~\citep{daulton2023hypervolume}. We select the queries in a round using the current posterior.

Our finite-domain target is the set of designs that no other design improves strictly in every objective. Under the no-ties assumption in Section~\ref{sec:mobo}, this target coincides with the conventional Pareto set. We express correctness of a candidate set through two requirements. Every selected design must be nondominated, and every excluded design must be dominated by a selected design. Both requirements reduce to pairwise comparisons between objective values. This formulation leads to four contributions.
\begin{itemize}[leftmargin=*]
\item A verification tree that propagates comparison scores through conjunctions, disjunctions, and finite quantifiers, then identifies a comparison that determines the root score (Section~\ref{sec:optpredlogic}).
\item A confidence-bound score for exact certification under no ties and an expected-improvement score with a per-comparison posterior tolerance bound (Section~\ref{sec:pareto-verification}).
\item An availability mask for selecting at most one query per objective (Section~\ref{sec:availability}). We use the first query in each nonempty batch to bound the cumulative root score of the confidence-bound variant (Lemma~\ref{lemma:cumregret}).
\item A two-sided additive error for dominated selections and inadequate coverage (Lemma~\ref{lemma:perform}) and an evaluation on five finite-domain benchmarks (Section~\ref{sec:experiment}).
\end{itemize}

\section{Optimistic Predicate Logic}
\label{sec:optpredlogic}
An optimization method can express the correctness of its current recommendation as a logical formula. We construct an acquisition rule by propagating scores from the atomic comparisons in that formula and tracing the root score back to a comparison that can be queried. We first define what a score can certify about a predicate.


\begin{figure}
\tikzmath{
\rectx=0; \recty=0; \rectwidth=3.5; \rectheight=0.8; 
\gtratio=0.52; 
\posratio=0.6; 
\negratio=0.44; 
}
\begin{minipage}{0.55\textwidth}
\centering
\begin{tabular}{@{}c@{}c@{}}
\begin{tikzpicture}[scale=0.7]
\path[pattern=north east lines,opacity=1] plot coordinates {(\rectx, \recty) (\rectx + \rectwidth*\gtratio, \recty) (\rectx + \rectwidth*\gtratio, \recty + \rectheight) (\rectx, \recty + \rectheight)};

\draw[very thick,black] (\rectx + \rectwidth*\gtratio, \recty) -- (\rectx + \rectwidth*\gtratio, \recty + \rectheight);

\draw[black,opacity=1] (\rectx, \recty) -- (\rectx + \rectwidth, \recty) -- (\rectx + \rectwidth, \recty + \rectheight) -- (\rectx, \recty + \rectheight) -- (\rectx, \recty);

\draw[very thick, black] (\rectx + \rectwidth*\gtratio, \recty) -- (\rectx + \rectwidth*\gtratio, \recty + \rectheight + 0.68);

\node[opacity=0] at (\rectx + 0.9, \recty - 0.36) {\small{possible~{\bf{T}}}};
\node[opacity=0] at (\rectx + \rectwidth*\posratio + 0.9, \recty - 0.3) {\small{known~{\bf{F}}}};

\node[opacity=0] at (\rectx + 0.58, \recty + \rectheight + 0.36) {\small{known~{\bf{T}}}};
\node[opacity=0] at (\rectx + \rectwidth*\negratio + 1.1, \recty + \rectheight + 0.3) {\small{possible~{\bf{F}}}};

\node[] at (\rectx, \recty + \rectheight + 0.3) {\small{$\predip(\bz) =~$}};
\node[] at (\rectx + \rectwidth*\gtratio*0.5, \recty + \rectheight + 0.3) {\small{$1$}};
\node[] at (\rectx + \rectwidth*\gtratio*0.5 + \rectwidth*0.5, \recty + \rectheight + 0.3) {\small{$0$}};

\node[] at (\rectx + \rectwidth*\gtratio*0.5, \recty + \rectheight*0.5) {\textcolor{black}{\bf{T}}};
\node[] at (\rectx + \rectwidth*\gtratio*0.5 + \rectwidth*0.5, \recty + \rectheight*0.5) {\textcolor{black}{\bf{F}}};

\node[opacity=0] at (\rectx, \recty + \rectheight + 0.3) {\small{$\estitrue{\predip}(\bz) =~$}};
\node[opacity=0] at (\rectx + \rectwidth*\posratio*0.5, \recty + \rectheight + 0.3) {\small{$1$}};
\node[opacity=0] at (\rectx + \rectwidth*\posratio*0.5 + \rectwidth*0.5, \recty + \rectheight + 0.3) {\small{$0$}};

\node[opacity=0] at (\rectx, \recty - 0.25) {\small{$\estifalse{\predip}(\bz) =~$}};
\node[opacity=0] at (\rectx + \rectwidth*\negratio*0.5, \recty - 0.3) {\small{$0$}};
\node[opacity=0] at (\rectx + \rectwidth*\negratio*0.5 + \rectwidth*0.5, \recty - 0.3) {\small{$1$}};

\node[] at (\rectx-0.7, \recty) {(a\tsub{1})};
\end{tikzpicture}
&
\begin{tikzpicture}[scale=0.7] 
\path[pattern=north east lines,opacity=1] plot coordinates {(\rectx, \recty) (\rectx + \rectwidth*\gtratio, \recty) (\rectx + \rectwidth*\gtratio, \recty + \rectheight) (\rectx, \recty + \rectheight)};

\draw[very thick,black] (\rectx + \rectwidth*\gtratio, \recty) -- (\rectx + \rectwidth*\gtratio, \recty + \rectheight);

\path[fill=orange,opacity=0.75] plot coordinates {(\rectx + \rectwidth*\posratio, \recty) (\rectx + \rectwidth, \recty) (\rectx + \rectwidth, \recty + \rectheight) (\rectx + \rectwidth*\posratio, \recty + \rectheight)};

\path[fill=green,opacity=0.75] plot coordinates {(\rectx, \recty) (\rectx + \rectwidth*\posratio, \recty) (\rectx + \rectwidth*\posratio, \recty + \rectheight) (\rectx, \recty + \rectheight)};




\draw[black,opacity=1] (\rectx, \recty) -- (\rectx + \rectwidth, \recty) -- (\rectx + \rectwidth, \recty + \rectheight) -- (\rectx, \recty + \rectheight) -- (\rectx, \recty);

\draw[very thick,densely dashed, black] (\rectx + \rectwidth*\posratio, \recty - 0.6) -- (\rectx + \rectwidth*\posratio, \recty + \rectheight + 0.68);

\draw[very thick,densely dotted, black, opacity=0] (\rectx + \rectwidth*\negratio, \recty) -- (\rectx + \rectwidth*\negratio, \recty + \rectheight + 0.68);

\node[] at (\rectx + 0.9, \recty - 0.36) {\textcolor{darkgreen}{\small{possible~{\bf{T}}}}};
\node[] at (\rectx + \rectwidth*\posratio + 0.9, \recty - 0.3) {\small{known~{\bf{F}}}};

\node[opacity=0] at (\rectx + 0.58, \recty + \rectheight + 0.36) {\small{known~{\bf{T}}}};
\node[opacity=0] at (\rectx + \rectwidth*\negratio + 1.1, \recty + \rectheight + 0.3) {\small{possible~{\bf{F}}}};

\node[] at (\rectx, \recty + \rectheight + 0.3) {\small{$\estitrue{\predip}(\bz) =~$}};
\node[] at (\rectx + \rectwidth*\posratio*0.5, \recty + \rectheight + 0.3) {\small{$1$}};
\node[] at (\rectx + \rectwidth*\posratio*0.5 + \rectwidth*0.5, \recty + \rectheight + 0.3) {\small{$0$}};

\node[opacity=0] at (\rectx, \recty - 0.25) {\small{$\estifalse{\predip}(\bz) =~$}};
\node[opacity=0] at (\rectx + \rectwidth*\negratio*0.5, \recty - 0.3) {\small{$0$}};
\node[opacity=0] at (\rectx + \rectwidth*\negratio*0.5 + \rectwidth*0.5, \recty - 0.3) {\small{$1$}};

\node[] at (\rectx + \rectwidth*\posratio*0.5 + \rectwidth*0.5, \recty + \rectheight*0.5) {\textcolor{black}{\small{$\bm{\mcl{K}}$}}};

\node[] at (\rectx-0.7, \recty) {(a\tsub{2})};
\end{tikzpicture}
\\
\begin{tikzpicture}[scale=0.7] 
\path[pattern=north east lines,opacity=1] plot coordinates {(\rectx, \recty) (\rectx + \rectwidth*\gtratio, \recty) (\rectx + \rectwidth*\gtratio, \recty + \rectheight) (\rectx, \recty + \rectheight)};

\draw[very thick,black] (\rectx + \rectwidth*\gtratio, \recty) -- (\rectx + \rectwidth*\gtratio, \recty + \rectheight);

\path[fill=MITRed,opacity=0.75] plot coordinates {(\rectx, \recty) (\rectx + \rectwidth*\negratio, \recty) (\rectx + \rectwidth*\negratio, \recty + \rectheight) (\rectx, \recty + \rectheight)};

\path[fill=green,opacity=0.75] plot coordinates {(\rectx + \rectwidth*\negratio, \recty) (\rectx + \rectwidth, \recty) (\rectx + \rectwidth, \recty + \rectheight) (\rectx + \rectwidth*\negratio, \recty + \rectheight)};

\draw[black,opacity=1] (\rectx, \recty) -- (\rectx + \rectwidth, \recty) -- (\rectx + \rectwidth, \recty + \rectheight) -- (\rectx, \recty + \rectheight) -- (\rectx, \recty);

\draw[very thick,densely dashed, black, opacity=0] (\rectx + \rectwidth*\posratio, \recty - 0.6) -- (\rectx + \rectwidth*\posratio, \recty + \rectheight);

\draw[very thick,densely dotted, black] (\rectx + \rectwidth*\negratio, \recty - 0.6) -- (\rectx + \rectwidth*\negratio, \recty + \rectheight + 0.68);

\node[opacity=0] at (\rectx , \recty - 0.36) {\textcolor{darkgreen}{\small{possible~{\bf{T}}}}};
\node[opacity=0] at (\rectx + \rectwidth*\posratio + 0.9, \recty - 0.3) {\small{known~{\bf{F}}}};

\node[] at (\rectx + \rectwidth*\negratio*0.5, \recty + \rectheight*0.5) {\textcolor{white}{\small{$\bm{\mcl{K}}$}}};

\node[] at (\rectx + 0.58, \recty - 0.3) {\small{known~{\bf{T}}}};
\node[] at (\rectx + \rectwidth*\negratio + 1.1, \recty - 0.33) {\textcolor{darkgreen}{\small{possible~{\bf{F}}}}};

\node[] at (\rectx-0.2, \recty + \rectheight + 0.33) {\small{$\estifalse{\predip}(\bz) =~$}};
\node[] at (\rectx + \rectwidth*\negratio*0.5 + 0.2, \recty + \rectheight + 0.3) {\small{$0$}};
\node[] at (\rectx + \rectwidth*\negratio*0.5 + \rectwidth*0.5, \recty + \rectheight + 0.3) {\small{$1$}};

\node[] at (\rectx-0.8, \recty) {(a\tsub{3})};
\end{tikzpicture}
&
\begin{tikzpicture}[scale=0.7]
\path[pattern=north east lines,opacity=1] plot coordinates {(\rectx, \recty) (\rectx + \rectwidth*\gtratio, \recty) (\rectx + \rectwidth*\gtratio, \recty + \rectheight) (\rectx, \recty + \rectheight)};

\draw[very thick,black] (\rectx + \rectwidth*\gtratio, \recty) -- (\rectx + \rectwidth*\gtratio, \recty + \rectheight);

\path[fill=orange,opacity=0.75] plot coordinates {(\rectx + \rectwidth*\posratio, \recty) (\rectx + \rectwidth, \recty) (\rectx + \rectwidth, \recty + \rectheight) (\rectx + \rectwidth*\posratio, \recty + \rectheight)};


\path[fill=MITRed,opacity=0.75] plot coordinates {(\rectx, \recty) (\rectx + \rectwidth*\negratio, \recty) (\rectx + \rectwidth*\negratio, \recty + \rectheight) (\rectx, \recty + \rectheight)};


\path[fill=green,opacity=0.75] plot coordinates {(\rectx + \rectwidth*\negratio, \recty) (\rectx + \rectwidth*\posratio, \recty) (\rectx + \rectwidth*\posratio, \recty + \rectheight) (\rectx + \rectwidth*\negratio, \recty + \rectheight)};

\draw[black,opacity=1] (\rectx, \recty) -- (\rectx + \rectwidth, \recty) -- (\rectx + \rectwidth, \recty + \rectheight) -- (\rectx, \recty + \rectheight) -- (\rectx, \recty);

\draw[very thick,densely dashed, black] (\rectx + \rectwidth*\posratio, \recty - 0.6) -- (\rectx + \rectwidth*\posratio, \recty + \rectheight);

\draw[very thick,densely dotted, black] (\rectx + \rectwidth*\negratio, \recty) -- (\rectx + \rectwidth*\negratio, \recty + \rectheight + 0.68);

\node[] at (\rectx + 0.9, \recty - 0.36) {\textcolor{darkgreen}{\small{possible~{\bf{T}}}}};
\node[] at (\rectx + \rectwidth*\posratio + 0.9, \recty - 0.3) {\small{known~{\bf{F}}}};

\node[] at (\rectx + 0.58, \recty + \rectheight + 0.36) {\small{known~{\bf{T}}}};
\node[] at (\rectx + \rectwidth*\negratio + 1.1, \recty + \rectheight + 0.3) {\textcolor{darkgreen}{\small{possible~{\bf{F}}}}};

\node[] at (\rectx + \rectwidth*\negratio*0.5, \recty + \rectheight*0.5) {\textcolor{white}{\small{$\bm{\mcl{K}}$}}};
\node[] at (\rectx + \rectwidth*\posratio*0.5 + \rectwidth*0.5, \recty + \rectheight*0.5) {\textcolor{black}{\small{$\bm{\mcl{K}}$}}};

\node[opacity=0] at (\rectx, \recty + \rectheight + 0.3) {\small{$\estitrue{\predip}(\bz) =~$}};
\node[opacity=0] at (\rectx + \rectwidth*\posratio*0.5, \recty + \rectheight + 0.3) {\small{$1$}};
\node[opacity=0] at (\rectx + \rectwidth*\posratio*0.5 + \rectwidth*0.5, \recty + \rectheight + 0.3) {\small{$0$}};

\node[opacity=0] at (\rectx, \recty - 0.25) {\small{$\estifalse{\predip}(\bz) =~$}};
\node[opacity=0] at (\rectx + \rectwidth*\negratio*0.5, \recty - 0.3) {\small{$0$}};
\node[opacity=0] at (\rectx + \rectwidth*\negratio*0.5 + \rectwidth*0.5, \recty - 0.3) {\small{$1$}};

\node[] at (\rectx-0.6, \recty) {(a\tsub{4})};
\end{tikzpicture}
\end{tabular}
\end{minipage}
\vline
\vspace{3mm}
\begin{minipage}{0.37\textwidth}
\centering
\begin{tabular}{@{}cc@{}}
\begin{tikzpicture}[node distance=0.25cm]

\node[draw, fill=white, inner sep=0.05cm, minimum width=0.9cm, minimum height=0.5cm] (main1) {\small{$\textcolor{black}{\predip(\bz)}$}};
\node[draw, fill=gray, inner sep=0.05cm, minimum width=0.9cm, minimum height=0.5cm, right=of main1, xshift=-0.3cm] (main2) {\small{$\textcolor{white}{\neg \predip(\bz)}$}};

\node[  inner sep=0.05cm, minimum width=0.9cm, minimum height=0.5cm,below=of main1, xshift=-0.0cm] (edge1) {\small{$\wedge_{i}$}};
\node[  inner sep=0.05cm, minimum width=0.9cm, minimum height=0.5cm, right=of edge1, xshift=-0.25cm] (edge2) {\small{$\vee_{i}$}};

\node[draw, fill=white, inner sep=0.05cm, minimum width=0.9cm, minimum height=0.5cm,below=of main1, xshift=-0.05cm, yshift=-1cm] (child1) {\small{$\textcolor{black}{\prediq_i(\bz)}$}};
\node[draw, fill=gray, inner sep=0.05cm, minimum width=0.9cm, minimum height=0.5cm, right=of child1, xshift=-0.3cm] (child2) {\small{$\textcolor{white}{\neg \prediq_i(\bz)}$}};

\draw[-, black, transform canvas={xshift=-0.0cm}] (main1) edge (edge1);
\draw[->, black, transform canvas={xshift=-0.0cm}] (edge1) edge (child1);
\draw[-, black, transform canvas={xshift=0.0cm}] (main2) edge (edge2);
\draw[->, black, transform canvas={xshift=0.0cm}] (edge2) edge (child2);

\end{tikzpicture}
\hspace{-5mm}
&
\begin{tikzpicture}[node distance=0.25cm]

\node[draw, fill=white, inner sep=0.05cm, minimum width=0.9cm, minimum height=0.5cm] (main1) {\small{$\textcolor{black}{\optimeasuretrue{\predip}(\bz)}$}};
\node[draw, fill=gray, inner sep=0.05cm, minimum width=0.9cm, minimum height=0.5cm, right=of main1, xshift=-0.3cm] (main2) {\small{$\textcolor{white}{\optimeasurefalse{\predip}(\bz)}$}};

\node[  inner sep=0.05cm, minimum width=0.9cm, minimum height=0.5cm,below=of main1, xshift=-0.0cm] (edge1) {\small{$\min_{i}$}};
\node[  inner sep=0.05cm, minimum width=0.9cm, minimum height=0.5cm, right=of edge1, xshift=-0.0cm, yshift=-0.05cm] (edge2) {\small{$\max_{i}$}};

\node[draw, fill=white, inner sep=0.05cm, minimum width=0.9cm, minimum height=0.5cm,below=of main1, xshift=-0.05cm, yshift=-1cm] (child1) {\small{$\textcolor{black}{\optimeasuretrue{\prediq_i}(\bz)}$}};
\node[draw, fill=gray, inner sep=0.05cm, minimum width=0.9cm, minimum height=0.5cm, right=of child1, xshift=-0.3cm] (child2) {\small{$\textcolor{white}{\optimeasurefalse{\prediq_i}(\bz)}$}};

\draw[-, black, transform canvas={xshift=-0.0cm}] (main1) edge (edge1);
\draw[->, black, transform canvas={xshift=-0.0cm}] (edge1) edge (child1);
\draw[-, black, transform canvas={xshift=0.0cm}] (main2) edge (edge2);
\draw[->, black, transform canvas={xshift=0.0cm}] (edge2) edge (child2);
\end{tikzpicture}
\vspace{2mm}
\\
(b\tsub{1}) Predicate tree
&
(b\tsub{2}) VY-tree
\end{tabular}
\end{minipage}
\caption{Panels (a\tsub{1})--(a\tsub{4}) show the predicate~$\predip$, the optimistic estimates of~$\predip$ and~$\neg\predip$, and their knowledge sets~$\mcl{K}$, respectively. Solid, dashed, and dotted lines mark the boundaries of the predicate and the two estimates. In (a\tsub{4}), red denotes certified truth, orange denotes certified falsity, and green denotes inputs compatible with either value. Panels (b\tsub{1}) and (b\tsub{2}) show a compound predicate and the corresponding VY-tree.}
\label{fig:venntree}
\end{figure}
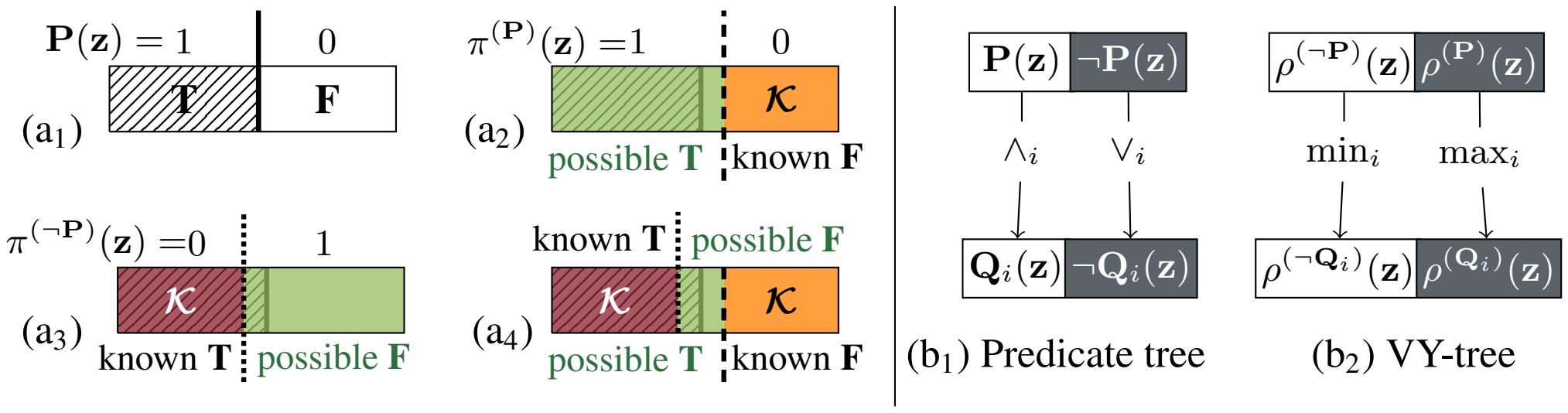

Let~$\predip:\mcl{Z}\to\{0,1\}$ be a predicate, with~$1$ representing true and~$0$ representing false. Its truth value at~$\bz\in\mcl{Z}$ is unknown. We seek to infer it from observations of the underlying quantities.

\subsection{Optimistic Estimates and Knowledge Sets}

\begin{definition}[Optimistic estimate]
\label{def:optimism}
An \emph{optimistic estimate} of~$\predip$ is an indicator~$\estitrue{\predip}:\mcl{Z}\to\{0,1\}$ that satisfies
\begin{align}
\predip(\bz)=1 &\Rightarrow \estitrue{\predip}(\bz)=1 \quad\text{for every }\bz\in\mcl{Z}. \label{eq:optdef1} \\
\intertext{Equivalently,}
\estitrue{\predip}(\bz)=0 &\Rightarrow \predip(\bz)=0 \quad\text{for every }\bz\in\mcl{Z}. \label{eq:optdefcontra}
\end{align}
\end{definition}
An optimistic estimate may equal one when the predicate is false. If the estimate equals zero, the predicate is false. Figure~\ref{fig:venntree}(a\tsub{2}) illustrates the two regions.

\begin{definition}[Knowledge set]
\label{def:knowledgeset}
The \emph{knowledge set}~$\mcl{K}(\esti{\predip})$ of an estimate contains the inputs at which the estimate is certified to equal the predicate. For an optimistic estimate, set
$\mcl{K}(\estitrue{\predip})\triangleq\{\bz\in\mcl{Z}:\estitrue{\predip}(\bz)=0\}$.
On this set,~$\estitrue{\predip}(\bz)=\predip(\bz)=0$ (Appendix~\ref{app:knowledgeset}).
\end{definition}

\begin{lemma}[Closure under conjunction]
\label{lemma:closedconjunction}
If~$\estitrue{\predip}_1$ and~$\estitrue{\predip}_2$ are optimistic estimates of~$\predip$, their pointwise conjunction is also an optimistic estimate of~$\predip$, with
\[
\mcl{K}(\estitrue{\predip}_1\wedge\estitrue{\predip}_2)
=\mcl{K}(\estitrue{\predip}_1)\cup\mcl{K}(\estitrue{\predip}_2).
\]
\end{lemma}
The conjunction certifies falsity wherever either estimate does (Appendix~\ref{app:closedconjunction}). To certify truth, apply the same construction to~$\neg\predip$. Write~$\estifalse{\predip}$ for an optimistic estimate of~$\neg\predip$. A zero of~$\estifalse{\predip}$ certifies truth, and a zero of~$\estitrue{\predip}$ certifies falsity. If both estimates equal one, either truth value is compatible with the pair of estimates (Figure~\ref{fig:venntree}(a\tsub{4})).

\begin{definition}[Compatible estimate]
\label{def:consistent}
An estimate~$\esti{\predip}(\bz)$ is \emph{compatible} with the pair~$(\estifalse{\predip}(\bz),\estitrue{\predip}(\bz))$ if it matches the certified truth value whenever either optimistic estimate equals zero. If both equal one, either estimate is compatible.
\end{definition}

\subsection{Optimistic Estimates from Verification Scores}
\label{sec:regretopt}

A pair of nonnegative scores can encode the two truth certificates and rank unresolved predicates for sampling. The endpoint conditions specify the certificates. The model and task determine the meaning of positive scores.

\begin{definition}[Logical regret-surrogate pair]
\label{def:regret}
A \emph{logical regret-surrogate pair} for~$\predip(\bz)$ consists of nonnegative extended-real scores~$\optimeasurefalse{\predip}(\bz)$ and~$\optimeasuretrue{\predip}(\bz)$ satisfying
\begin{equation}
\begin{aligned}
\optimeasurefalse{\predip}(\bz) = 0 &\Rightarrow \big(\predip(\bz) = 1 \ \wedge\ \optimeasuretrue{\predip}(\bz) = \infty\big),\\
\optimeasuretrue{\predip}(\bz) = 0 &\Rightarrow \big(\predip(\bz) = 0 \ \wedge\ \optimeasurefalse{\predip}(\bz) = \infty\big)
\end{aligned}
\label{eq:optmeasurecond2}
\end{equation}
for every~$\bz\in\mcl{Z}$.
\end{definition}
Only zero is a certificate in~\eqref{eq:optmeasurecond2}. A score of infinity can occur alongside a zero score for the opposite truth value. Infinity alone provides no certificate. Any ordering of positive scores for query selection follows from the choice of surrogate.

\begin{lemma}[Indicator construction from the two scores]
\label{lemma:constructoptimisticest}
Define~$\estitrue{\predip}(\bz)\triangleq\mbbm{1}_{\optimeasuretrue{\predip}(\bz)>0}$ and~$\estifalse{\predip}(\bz)\triangleq\mbbm{1}_{\optimeasurefalse{\predip}(\bz)>0}$. These are optimistic estimates of~$\predip$ and~$\neg\predip$, respectively.
\end{lemma}
A zero in the score pair therefore supplies a zero optimistic indicator for the opposite signed predicate (Appendix~\ref{app:optestconstruct}). We call
$\optimeasuremin{\predip}(\bz)\triangleq\min\{\optimeasurefalse{\predip}(\bz),\optimeasuretrue{\predip}(\bz)\}$
the \emph{resolution score}. When that score is zero, the position of the zero identifies the certified truth value.

\subsection{Logic-to-VY Compilation}
\label{sec:tree}

At iteration~$t$, the VY framework uses a current output~$h_t$, a finite logical formula~$\Phi_t\triangleq\operatorname{Correct}(h_t)$ specifying when the output is correct, scores for its atomic literals, and a decoder~$\kappa_t$ that maps a selected literal to a feasible observation. The formula takes \emph{negation normal form}, with negation applied only to atoms. Finite universal and existential quantifiers give conjunction and disjunction gates, respectively. Replacing each gate in the predicate tree by a numerical operation gives the VY-tree in Figure~\ref{fig:venntree}(b\tsub{2}).

For a signed formula~$\psi$, let~$V_t(\psi)\in[0,\infty]$ be its \emph{verification score}. In the notation of Definition~\ref{def:regret},
\[
V_t(\predip(\bz))=\optimeasurefalse{\predip}(\bz),
\qquad
V_t(\neg\predip(\bz))=\optimeasuretrue{\predip}(\bz).
\]
When the scores satisfy~\eqref{eq:optmeasurecond2}, a zero in~$\big(V_t(\psi),V_t(\neg\psi)\big)$ certifies the corresponding signed formula. Strictly positive atomic scores can also rank queries. They provide no leaf certificates. The gates propagate the scores as follows.
\begin{center}
\begin{tabular}{lll}
\toprule
logical node & verification requirement & VY propagation\\
\midrule
$\bigwedge_i\psi_i$ or $\forall i\,\psi_i$ & verify every child & $\max_i V_t(\psi_i)$\\
$\bigvee_i\psi_i$ or $\exists i\,\psi_i$ & verify one child & $\min_i V_t(\psi_i)$\\
atomic literal~$\ell$ & task-specific evidence & supplied score~$V_t(\ell)$\\
\bottomrule
\end{tabular}
\end{center}
Negating a formula exchanges conjunction with disjunction and universal with existential quantification. The table therefore applies to both~$\psi$ and~$\neg\psi$. Empty conjunctions are true and empty disjunctions are false, encoded by~$\max\emptyset=0$ and~$\min\emptyset=\infty$ on the score domain~$[0,\infty]$.

We define the root \emph{verification yield} for the current output as
\begin{equation}
Y_t(\Phi_t)\triangleq V_t(\Phi_t).
\label{eq:vy-yield}
\end{equation}
With endpoint-valid scores,~$Y_t(\Phi_t)=0$ certifies that~$h_t$ is correct. The MOBO rule uses this one-sided objective. To determine the truth value of either sign, use the \emph{resolution score}
\[
R_t(\Phi_t)\triangleq\min\{V_t(\Phi_t),V_t(\neg\Phi_t)\}.
\]
The position of a zero in this minimum distinguishes a certified output from a refuted one.

The application determines the certificate and the observation chosen for a literal. For example, single-objective minimization uses~$\Phi_t=\forall\bx\in\mcl{X},\,f(\hat{\bx}_t)\le f(\bx)$ for a candidate~$\hat{\bx}_t\in\mcl{X}$.
Constrained minimization can use
\[
\Phi_t=
\operatorname{Feas}(\hat{\bx}_t)
\wedge
\forall\bx\in\mcl{X},\,
\big(\neg\operatorname{Feas}(\bx)\vee f(\hat{\bx}_t)\le f(\bx)\big),
\qquad
\operatorname{Feas}(\bx)=\bigwedge_j[c_j(\bx)\le0].
\]
On a finite domain we can enumerate the quantified inputs. A continuous domain requires a way to optimize or approximate the corresponding extrema.

\begin{lemma}[VY propagation through conjunction]
Let~$\predip(\bz)=\bigwedge_{i=1}^k\prediq_i(\bz)$ and assume the child scores satisfy Definition~\ref{def:regret}. The verification scores of~$\predip(\bz)$ and~$\neg\predip(\bz)$ are
%
\begin{align*}
\optimeasurefalse{\predip}(\bz) = \max_{1\le i\le k} \optimeasurefalse{\prediq_i}(\bz)\ , \quad
\optimeasuretrue{\predip}(\bz) = \min_{1\le i\le k}  \optimeasuretrue{\prediq_i}(\bz)\ .
\end{align*}
Equivalently,~$V_t(\predip(\bz))=\max_iV_t(\prediq_i(\bz))$ and
$V_t(\neg\predip(\bz))=\min_iV_t(\neg\prediq_i(\bz))$.
Both scores satisfy the endpoint conditions of Definition~\ref{def:regret} (Appendix~\ref{app:forward}).
%
%
\label{lemma:forwardregret}
\end{lemma}

\begin{remark}[Critical-leaf tracing]
\label{remark:backtrack}
After evaluating the tree, trace a \emph{critical leaf} by following an~$\argmax$ child at each conjunction and an~$\argmin$ child at each disjunction. For example, at the conjunction in Lemma~\ref{lemma:forwardregret}, the trace follows~$\prediq_{i^\star}(\bz)$ with~$i^\star\in\argmax_i V_t(\prediq_i(\bz))$. Ties may be resolved deterministically. If~$R_t$ is the root objective, start at a signed branch achieving its minimum. The decoder~$\kappa_t$ maps the resulting literal to an observation. For a literal comparing two latent values, the decoder specifies which value to observe.
\end{remark}

\subsection{Availability-Aware VY Evaluation}
\label{sec:availability}

A measurement resource may be occupied by another query in the same batch. At batch position~$b$, let~$a_{t,b}(\ell)\in\{0,1\}$ indicate whether the decoder can act on literal~$\ell$. This mask leaves~$\Phi_t$ and the ordinary scores~$V_t$ unchanged. A second pass computes the \emph{actionable verification score}~$A_{t,b}(\psi)\in[0,\infty]\cup\{\bot\}$ for each signed formula~$\psi$. At a leaf,
\begin{equation}
A_{t,b}(\ell)=
\begin{cases}
0, & V_t(\ell)=0,\\
\bot, & V_t(\neg\ell)=0,\\
V_t(\ell), & V_t(\ell)>0,\ V_t(\neg\ell)>0,\ a_{t,b}(\ell)=1,\\
\bot, & V_t(\ell)>0,\ V_t(\neg\ell)>0,\ a_{t,b}(\ell)=0.
\end{cases}
\label{eq:actionable-leaf}
\end{equation}
An internal node likewise receives~$0$ if~$V_t(\psi)=0$ and~$\bot$ if~$V_t(\neg\psi)=0$. In the remaining case, apply the ordinary gate to children with actionable scores in~$(0,\infty]$. Assign~$\bot$ if no child qualifies.

\begin{definition}[Logical status and query availability]
\label{def:block}
A signed goal~$\psi$ is \emph{verified} if~$V_t(\psi)=0$, \emph{refuted} if~$V_t(\neg\psi)=0$, and \emph{unresolved} if both scores are positive. An unresolved goal is \emph{actionable} at batch position~$b$ if~$A_{t,b}(\psi)\in(0,\infty]$, and \emph{blocked} if~$A_{t,b}(\psi)=\bot$.
\end{definition}
The same~$\bot$ symbol suppresses a refuted branch and records the absence of an available path for an unresolved branch. The ordinary scores distinguish these cases. An actionable path is a basis for selecting a measurement. Its existence does not guarantee that the resulting observation can resolve the root.

For one-sided verification, write~$A^Y_{t,b}(\Phi_t)\triangleq A_{t,b}(\Phi_t)$. For resolution, stop if~$R_t(\Phi_t)=0$. Otherwise, choose the signed branch with the smallest actionable score in~$(0,\infty]$, if one exists.

\begin{example}
\label{example:blocked}
Let~$\predip=\prediq_b\wedge\prediq_a$, where~$\prediq_b$ is unresolved and unavailable. If~$\prediq_a$ is verified, the conjunction is blocked. If~$\prediq_a$ is unresolved and available, the conjunction is actionable. An observation that certifies~$\prediq_a$ false would refute the conjunction, and certifying it true would leave the conjunction unresolved.
\end{example}

Critical-leaf tracing follows the gate choices on children with actionable scores in~$(0,\infty]$ (Remark~\ref{remark:backtrack}). The decoder converts the chosen leaf to a query. Update the mask and compute the next actionable pass using the same ordinary scores. Batch construction stops when there is no eligible root branch or the resource budget is exhausted (Algorithm~\ref{algo:getleaf}). Appendix~\ref{app:residual} gives an equivalent recursion for the actionable scores using neutral numerical values and an eligibility indicator.

\begin{remark}[First-query equivalence]
\label{remark:backtrack2}
If every query resource is available and the ordinary root score is finite and positive, both passes give the same critical paths, with the same query under the same deterministic tie rule (Appendix~\ref{app:blocktree}). In MOBO, this condition holds for the first query of a nonempty OPL-CB batch under the hypotheses of Lemma~\ref{lemma:finiteucbsource}.
\end{remark}

\section{Multi-Objective Bayesian Optimization}
\label{sec:mobo}

\subsection{Pareto Set under Strict Componentwise Dominance}

We seek the Pareto set for a nonempty collection~$\mcl{F}$ of unknown objectives to maximize over a common nonempty finite domain~$\mcl{X}\subseteq\mbb{R}^d$~\citep{zuluaga2013active,zuluaga16}.
Let~$\bfu(\bx)\triangleq (f(\bx))_{f\in\mcl{F}}$ be the objective vector at~$\bx$.
We write~$\bfu(\bx)\succ\bfu(\bx')$ for \emph{strict componentwise dominance}, meaning~$f(\bx)>f(\bx')$ for every~$f\in\mcl{F}$.
Our target~$\mcl{P}^*\subseteq\mcl{X}$ consists of designs with no strictly componentwise dominating competitor:
\begin{equation}
\bx\in\mcl{P}^* \quad\Longleftrightarrow\quad
\forall\bx'\in\mcl{X}\setminus\{\bx\},\ \bfu(\bx')\nsucc\bfu(\bx),
\label{eq:paretooptimal}
\end{equation}
where~$\nsucc$ is the negation of~$\succ$.
Conventional Pareto dominance requires improvement in at least one objective and no decrease in the others.
The two relations coincide when distinct designs have different values in every objective. Appendix~\ref{app:equality} treats objectives with ties.

For any candidate set~$\mcl{S}\subseteq\mcl{X}$, define the predicates
$\predisucc(\bx,\bx')\triangleq\mbbm{1}_{\bfu(\bx)\succ\bfu(\bx')}$ and
$\predipar(\bx,\mcl{S})\triangleq\mbbm{1}_{\forall\bx'\in\mcl{S},\ \bfu(\bx')\nsucc\bfu(\bx)}$.
At iteration~$t$, we denote the recommended set by~$\estipar_t$.

\subsection{Gaussian Process Model}

We model the objectives with independent \emph{Gaussian processes}~(GPs)~\citep{rasmussen06}.
The prior for objective~$f$ has mean~$m_f$ and covariance function~$k_f$.
At the~$i$th measurement of~$f$, we observe~$y_{f,i}=f(\bx_{f,i})+\eta_{f,i}$, with~$\eta_{f,i}\sim\mcl{N}(0,\sigma_n^2)$ and~$\sigma_n^2>0$.
The noises are independent across measurements and objectives and independent of the latent functions.
Let~$((\bx_{f,i},y_{f,i}))_{i=1}^{n_{f,t}}$ be the observation sequence before iteration~$t$. Repeated measurements at the same input are allowed.

Write~$\by_{f,t}=(y_{f,i})_{i=1}^{n_{f,t}}$, $\mbf{m}_{f,t}=(m_f(\bx_{f,i}))_{i=1}^{n_{f,t}}$, $\mbf{k}_{f,t}(\bx)=(k_f(\bx,\bx_{f,i}))_{i=1}^{n_{f,t}}$ and $\mbf{K}_{f,t}=(k_f(\bx_{f,i},\bx_{f,j}))_{i,j=1}^{n_{f,t}}$.
The posterior mean and covariance of~$f$ are
\begin{align*}
\mu_{f,t}(\bx) &\triangleq m_f(\bx)+\mbf{k}_{f,t}(\bx)^\top
(\mbf{K}_{f,t}+\sigma_n^2\mbf{I})^{-1}(\by_{f,t}-\mbf{m}_{f,t}),\\
k_{f,t}(\bx,\bx')&\triangleq k_f(\bx,\bx')-\mbf{k}_{f,t}(\bx)^\top
(\mbf{K}_{f,t}+\sigma_n^2\mbf{I})^{-1}\mbf{k}_{f,t}(\bx'),
\end{align*}
where~$\mbf{I}$ is the identity matrix. Write~$\sigma_{f,t}(\bx)=\sqrt{k_{f,t}(\bx,\bx)}$ for the posterior standard deviation of the latent objective.

\begin{assumption}[Distinct Objective Values]
\label{assumption:noties}
For every~$f\in\mcl{F}$ and every pair of distinct inputs~$\bx,\bx'\in\mcl{X}$, $f(\bx)\ne f(\bx')$.
\end{assumption}

If each prior difference~$f(\bx)-f(\bx')$ has positive variance for distinct inputs, Assumption~\ref{assumption:noties} holds almost surely on the finite domain. Deterministic benchmark functions can have ties.

For the next lemma, the objectives follow the specified GP priors with fixed means, covariance functions and noise variance. The choice of measurements can depend on observations already collected.

\begin{lemma}[Simultaneous Confidence Bounds]
\label{lemma:confevent}
For~$\delta\in(0,1)$, let~$\beta_t=2\log(|\mcl{F}|\,|\mcl{X}|\,\pi^2t^2/(6\delta))$.
Set~$l_{f,t}(\bx)=\mu_{f,t}(\bx)-\sqrt{\beta_t}\,\sigma_{f,t}(\bx)$ and
$u_{f,t}(\bx)=\mu_{f,t}(\bx)+\sqrt{\beta_t}\,\sigma_{f,t}(\bx)$.
Then
\begin{equation}
\Pr\!\left(\forall t\ge1,\ \forall f\in\mcl{F},\ \forall\bx\in\mcl{X},\
 l_{f,t}(\bx)\le f(\bx)\le u_{f,t}(\bx)\right)\ge1-\delta.
\label{eq:confevent}
\end{equation}
\end{lemma}

\begin{proof}
Conditional on the data before iteration~$t$, the Gaussian tail bound gives failure probability at most~$\exp(-\beta_t/2)$ for each fixed~$(f,\bx)$. A zero posterior variance gives failure probability zero.
The same upper bound holds after averaging over the data. Summing over~$t$, $f$ and~$\bx$ gives~$\delta$ because~$\sum_{t\ge1}t^{-2}=\pi^2/6$.
\end{proof}

\subsection{Pareto-Set Verification and Query Selection}
\label{sec:pareto-verification}







\textbf{MOBO Correctness Certificate.}
The recommended set~$\estipar_t$ is the Pareto set of the posterior means under strict componentwise dominance. We use it as the output~$h_t$ and verify the certificate~$\Phi_t^{\mathrm{MOBO}}\triangleq\predieq(\estipar_t,\mcl{P}^*)\triangleq\mbbm{1}_{\estipar_t=\mcl{P}^*}$.
Set equality requires both \emph{selected-point validity} and \emph{domain coverage}:
\begin{equation}
\begin{aligned}
\estipar_t\subseteq\mcl{P}^* &\quad\Longleftrightarrow\quad
\forall\bx\in\estipar_t,\ \predipar(\bx,\mcl{X}\setminus\{\bx\}),\\
\estipar_t\supseteq\mcl{P}^* &\quad\Longleftrightarrow\quad
\forall\bx\in\mcl{X}\setminus\estipar_t,\ \neg\predipar(\bx,\estipar_t).
\end{aligned}
\label{eq:supset}
\end{equation}
The first condition requires every selected design to be nondominated. The second requires a strictly dominating selected design for each excluded design (Appendix~\ref{app:paretosubset}).

Expanding these predicates gives objective comparisons
$\predilt(f,\bx,\bx')\triangleq\mbbm{1}_{f(\bx)<f(\bx')}$
and their negations. Under Assumption~\ref{assumption:noties}, we can represent a negated comparison by reversing the two distinct inputs. This gives the ordered triples~$(f,\bx,\bx')$ that index the leaves of the VY-tree in Appendix~\ref{app:mobotree}.

\textbf{Atomic Verification Scores.}
For~$D=f(\bx)-f(\bx')$, the two variants use an \emph{upper confidence bound}~(UCB) and \emph{expected improvement}~(EI):
\begin{equation}
\begin{aligned}
V^{\ucb}_t\!\left(\predilt(f,\bx,\bx')\right)
&\triangleq
\begin{cases}
\max\{0,u_{f,t}(\bx)-l_{f,t}(\bx')\}, & l_{f,t}(\bx)<u_{f,t}(\bx'),\\
\infty, & l_{f,t}(\bx)\ge u_{f,t}(\bx'),
\end{cases}\\
V^{\ei}_t\!\left(\predilt(f,\bx,\bx')\right)
&\triangleq \mbb{E}_t[\max\{0,D\}].
\end{aligned}
\label{eq:leafoptimeasure}
\end{equation}
Here~$\mbb{E}_t$ and~$\Pr_t$ refer to the GP posterior before iteration~$t$.
For EI,~$D$ is Gaussian with mean~$\mu_{f,t}(\bx)-\mu_{f,t}(\bx')$ and variance
$\sigma_{f,t}^2(\bx)+\sigma_{f,t}^2(\bx')-2k_{f,t}(\bx,\bx')$.
For the acquisition, we assume this difference variance is positive for every distinct pair. In that case all EI leaf scores are positive and serve only to rank queries.
For each comparison and tolerance~$\tau>0$, its EI score divided by~$\tau$ upper-bounds~$\Pr_t(D\ge\tau)$.
Under Assumption~\ref{assumption:noties} and on the simultaneous confidence event, the UCB scores satisfy the exact endpoint conditions of Definition~\ref{def:regret}. Appendix~\ref{app:ucbei} establishes these interpretations.

\textbf{Query Decoder.}
For the objective named by the selected comparison, we evaluate the input with the larger posterior standard deviation:
\[
\kappa_t\!\left(\predilt(f,\bx,\bx')\right)
\triangleq
\left(f,\argmax_{\tilde{\bx}\in\{\bx,\bx'\}}\sigma_{f,t}(\tilde{\bx})\right).
\]
We break ties deterministically.

\begin{algorithm}[H]
  \caption{Availability-Aware VY Batch Selection}
  \label{algo:mdecoupledshort}
\begin{algorithmic}[1]
  \STATE {\bfseries requires:} GP posterior means and marginal standard deviations, and either~$\beta_t$ for UCB or posterior covariances with positive pairwise difference variances for EI.
  \STATE Determine~$\estipar_t$, form~$\Phi_t^{\mathrm{MOBO}}$, and compute all atomic scores~$V_t(\ell)$.
  \STATE Set~$\mcl{S}_t=\emptyset$ and~$a_{t,1}(\ell)=1$ for every unresolved leaf~$\ell$.
  \WHILE{$|\mcl{S}_t| < |\mcl{F}|$}
    \STATE Set~$b=|\mcl{S}_t|+1$ and compute~$A_{t,b}$ by availability-aware VY evaluation.
    \STATE~$\ell_{t,b}=\texttt{critical\_leaf}(\Phi_t^{\mathrm{MOBO}},V_t,A_{t,b})$.
    \IF{$\ell_{t,b}=\varnothing$}
      \STATE {\bfseries break}
    \ENDIF
    \STATE~$(f_{t,b},\bx_{t,b})=\kappa_t(\ell_{t,b})$ and
    $\mcl{S}_t\leftarrow\mcl{S}_t\cup\{(f_{t,b},\bx_{t,b})\}$.
    \STATE Set~$a_{t,b+1}(\ell)=0$ for every unresolved leaf~$\ell$ involving~$f_{t,b}$ and retain all other availability values.
  \ENDWHILE
  \STATE {\bfseries return}~$\mcl{S}_t$
\end{algorithmic}
\end{algorithm}

\textbf{Non-Competitive Decoupled Queries.}
Algorithm~\ref{algo:mdecoupledshort} selects a batch~$\mcl{S}_t$ with at most one query per objective. After selecting a query for~$f$, it masks unresolved comparisons involving~$f$ for the remainder of the batch. The certificate and ordinary scores remain fixed while the availability-aware pass looks for a critical path through the remaining objectives. Selection ends when the routine returns no leaf or every objective has a query.

The VY-tree has constant height and~$\mcl{O}(|\mcl{X}|^2|\mcl{F}|)$ nodes, so each pass over its scores takes~$\mcl{O}(|\mcl{X}|^2|\mcl{F}|)$ time. The algorithm constructs the batch with at most~$|\mcl{F}|$ actionable passes (Appendix~\ref{app:mdecoupled}). With all objectives available at~$b=1$, the selected leaf attains the ordinary root score whenever that score is positive and finite.

\textbf{Cumulative Certificate-Score Bound.}
We bound the sum of the UCB root certificate scores using the first query in each batch.

\begin{lemma}[Cumulative UCB Certificate Score]
\label{lemma:cumregret}
Suppose the fixed GP conditions of Lemma~\ref{lemma:confevent} and Assumption~\ref{assumption:noties} hold.
With probability at least~$1-\delta$, for every horizon~$T$ at which Algorithm~\ref{algo:mdecoupledshort} has returned a nonempty UCB batch in every round~$t\in\{1,\ldots,T\}$,
\begin{align}
\sum_{t=1}^T \optimeasurefalse{\predieq}_{\ucb,t}(\estipar_t, \mcl{P}^*)
\le 2\beta_T^{1/2}\sqrt{T |\mcl{F}| C_k \gamma_{T} } .
\end{align}
Here, assume~$v_{\rm max}>0$ and define
\[
v_{\rm max}\triangleq\max_{f\in\mcl{F},\,\bx\in\mcl{X}}k_f(\bx,\bx),
\qquad
C_k\triangleq\frac{8v_{\rm max}}{\log(1+v_{\rm max}\sigma_n^{-2})},
\qquad
\gamma_T\triangleq\max_{f\in\mcl{F}}\gamma_{f,T}.
\]
For~$n\ge1$,~$\gamma_{f,n}$ is the maximum mutual information between latent values and noisy observations over all input sequences~$A_n=(\bx_1,\ldots,\bx_n)\in\mcl{X}^n$:
\[
\by_{f,A_n}\triangleq(f(\bx_i)+\eta_{f,i})_{i=1}^n,
\qquad \eta_{f,i}\stackrel{\mathrm{iid}}{\sim}\mcl{N}(0,\sigma_n^2),
\]
\[
\gamma_{f,n}\triangleq
\max_{A_n\in\mcl{X}^n}
I\!\left(\by_{f,A_n};(f(\bx_i))_{i=1}^n\right),
\qquad \gamma_{f,0}\triangleq0.
\]
Thus, repeated evaluations of the same input are allowed.
\end{lemma}
%

Averaging the bound in Lemma~\ref{lemma:cumregret} gives
\[
\min_{t\le T}\optimeasurefalse{\predieq}_{\ucb,t}(\estipar_t,\mcl{P}^*)
\le 2\beta_T^{1/2}\sqrt{\frac{|\mcl{F}|C_{k}\gamma_T}{T}}.
\]
The best-iterate UCB root score tends to zero along an infinite sequence of nonempty batches if~$\beta_T\gamma_T/T\to0$. A finite-time score of zero is a separate certificate.
Appendix~\ref{app:cumregret} bounds the score by the uncertainty at the first query in each round. The argument allows the other observations in earlier batches to inform that round's posterior. Its bound concerns the recommended sets and uses only the UCB score.

\textbf{Two-Sided Additive Error.}
The same tree yields a deterministic error for a candidate Pareto set. The UCB root score upper-bounds this error on the confidence event (Appendix~\ref{app:ucbei}).

\begin{lemma}[Two-Sided Additive Error]
\label{lemma:perform}
For any nonempty estimate~$\estipar\subseteq\mcl{X}$, propagate the leaf values
$\optimeasurefalse{\predilt}_\star(f,\bx,\bx')\triangleq\max\{0,f(\bx)-f(\bx')\}$ through the VY-tree in Figure~\ref{fig:moboregrettree}. The resulting root value is
\[
\begin{aligned}
\optimeasurefalse{\predieq}_\star(\estipar,\mcl{P}^*)=\max\Big\{&
\max_{\bx\in\estipar}\max_{\bx'\in\mcl{X}\setminus\{\bx\}}
\min_{f\in\mcl{F}}[f(\bx')-f(\bx)]_+,\\
&\max_{\bx\in\mcl{X}\setminus\estipar}\min_{\bx'\in\estipar}
\max_{f\in\mcl{F}}[f(\bx)-f(\bx')]_+\Big\},
\end{aligned}
\]
where~$[a]_+=\max\{0,a\}$ and a maximum over an empty index set is zero. The error is the smallest~$\epsilon\ge0$ such that, for each selected design and each competitor, at least one objective value of the competitor is at most the selected design's value plus~$\epsilon$, and each excluded design has a selected representative whose value in every objective is at least the excluded design's value minus~$\epsilon$. Under Assumption~\ref{assumption:noties}, zero error is equivalent to~$\estipar=\mcl{P}^*$.
\end{lemma}

\vspace{-0.7mm}
\section{Experiments}
\label{sec:experiment}

We compare OPL-CB and OPL-EI with two confidence-box acquisitions on five finite maximization tasks. The baseline labeled $\epsilon$-PAL adapts the acquisition rule from \emph{$\epsilon$-Pareto active learning} and its extension to noisy evaluations \citep{zuluaga16,barracosa2022bayesian}. It screens candidates using confidence bounds and then selects the candidate with the longest box diagonal. Our adaptation of the maximin rule of \citet{inatsu2024bounding}, labeled MIMA, selects the candidate with the largest maximin distance from its upper bound to the frontier of the lower bounds. Both baselines evaluate every objective at the chosen input. The OPL variants select an input separately for each objective and use uniformly sampled inputs for any objectives that remain when tracing stops. This fallback is specific to these runs. Each round uses one scalar observation per objective for all four acquisition policies.

\paragraph{Synthetic GP Tasks}
The GP-$2$-$0.1$ and GP-$5$-$0.3$ tasks use two and five objectives, respectively, on 100 inputs in $[0,1]^2$. The latent functions are sampled from GP posteriors conditioned on synthetic observations. The standard deviations of the Gaussian observation noise are $0.1$ and $0.3$, respectively. In each task, the latent functions are fixed across repetitions, and the initial designs and observation noise are resampled.

\paragraph{Engineering Benchmark Functions}
The other three tasks use the formulas and variable bounds of the Hatch, Beam, and Vehicle benchmarks \citep{tanabe2020easy}. Their input dimensions are $2$, $4$, and $5$, their numbers of objectives are $2$, $3$, and $3$, and their finite domains contain $100$, $1000$, and $1000$ inputs, respectively. The archived runs maximize the benchmark values as written, including the constraint-violation objectives in Hatch and Beam. The original engineering problems minimize those values. Hatch and Beam have repeated penalty values, so they do not satisfy Assumption~\ref{assumption:noties}.

\paragraph{Surrogate Models and Recommendations}
Each objective uses a constant-mean GP with a Mat\'ern-$5/2$ kernel and automatic relevance determination. We hold the hyperparameters fixed during sequential query selection. For the engineering tasks, the fitting data include noisy evaluations across the finite domain. The runs use an empirical confidence multiplier in place of the one in Lemma~\ref{lemma:confevent}. Appendix~\ref{app:experiments} gives the fitting and confidence settings. To evaluate the acquisitions under a common recommendation rule, we report the Pareto set of the posterior means for each policy. For the two baselines, we additionally report the Pareto set of the \emph{lower confidence bounds}~(LCBs), indicated by the \texttt{lcb} suffix in the legends. The recommendations and reference sets in the archived runs use conventional dominance, defined by weak improvement in every objective and strict improvement in at least one.

\paragraph{Evaluation Metric}
The plotted set error combines domain coverage with a penalty for strict componentwise domination among selected points. For an estimate~$\estipar$, the penalty is
\[
\max_{\bx,\bx'\in\estipar}\min_{f\in\mcl{F}}[f(\bx')-f(\bx)]_+.
\]
The coverage term is the second term in Lemma~\ref{lemma:perform}. The plotted error takes the maximum of these two terms. The selected-point term in Lemma~\ref{lemma:perform} compares each selected point with the full domain. We compute the reported scores with the true objective values, using the original output scales for Hatch and Vehicle and objective-wise standardization over the finite domain for Beam. The metric depends on these scales. We use 10 repetitions for Beam and 15 for each other task.

\begin{figure}
\centering
\begin{tabular}{@{}c@{}c@{}c@{}c@{}c@{}}
\multicolumn{5}{c}{\includegraphics[height=0.035\textwidth]{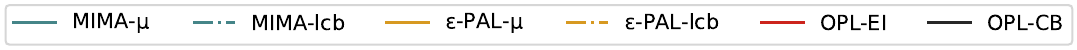}}
\\
\includegraphics[height=0.19\textwidth,trim=26bp 0 0 0,clip]{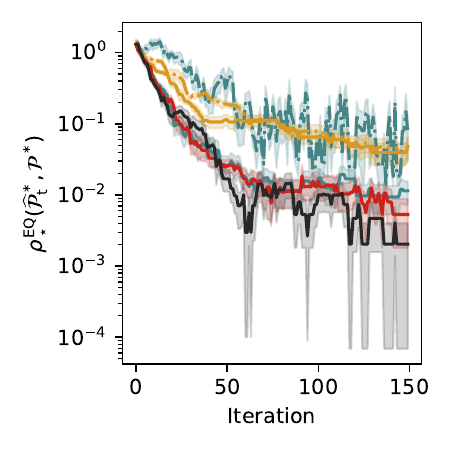}
&
\includegraphics[height=0.19\textwidth,trim=26bp 0 0 0,clip]{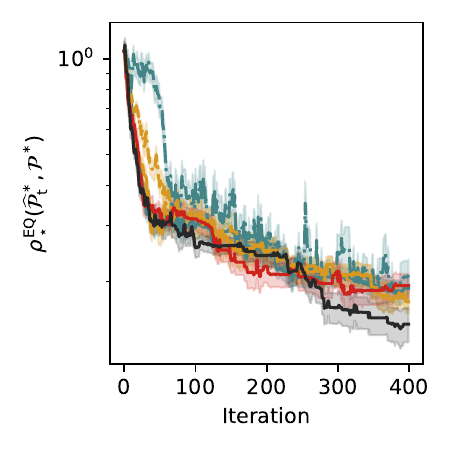}
&
\includegraphics[height=0.19\textwidth,trim=26bp 0 0 0,clip]{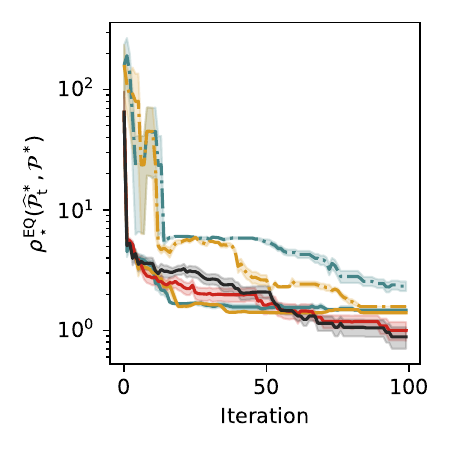}
&
\includegraphics[height=0.19\textwidth,trim=26bp 0 0 0,clip]{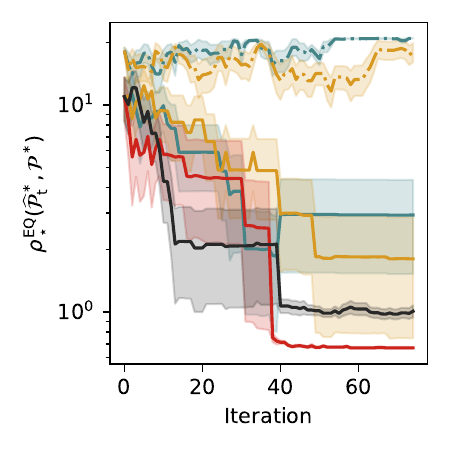}
&
\includegraphics[height=0.19\textwidth,trim=26bp 0 0 0,clip]{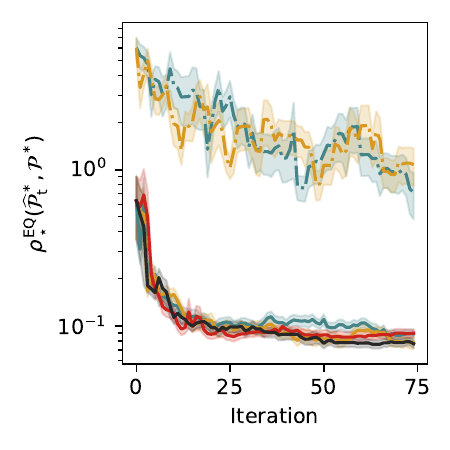}
\\
(a) GP-$2$-$0.1$
&
(b) GP-$5$-$0.3$
&
(c) Hatch
&
(d) Beam
&
(e) Vehicle
\end{tabular}
\caption{Mean set error on a logarithmic scale. Bands extend one standard-error estimate on either side of the mean, using 10 runs for Beam and 15 for each other task. Index~0 reports the recommendation from the initial observations. For Beam and Vehicle, the plots show indices~0--74 of the 100-round runs.}
\label{fig:experimentresult}
\end{figure}

\paragraph{Results}
At index~74 in Figure~\ref{fig:experimentresult}(d), the mean set error on Beam was $0.670\pm0.007$ for OPL-EI and $1.006\pm0.067$ for OPL-CB. On Vehicle, the ordering reversed at the same index, with $0.090\pm0.005$ for OPL-EI and $0.077\pm0.005$ for OPL-CB (Figure~\ref{fig:experimentresult}(e)). Here $\pm$ gives the plotted standard-error estimate. The posterior-mean recommendation had lower final displayed set error than the LCB recommendation for both baseline acquisitions on Beam and Vehicle. Appendix~\ref{app:experiments} reports the hypervolume differences and classification counts.

\section{Limitations}
\label{sec:limitations}

Each pass enumerates objective comparisons over a finite domain and costs~$\mcl{O}(|\mcl{X}|^2|\mcl{F}|)$. A direct implementation repeats the availability pass up to~$|\mcl{F}|$ times per round. Large or continuous domains would require an alternative to enumeration.

The zero-score guarantee for OPL-CB uses Assumption~\ref{assumption:noties}. With ties, the deterministic additive error can be zero for more than one estimate because weak coverage of an excluded design permits equality (Appendix~\ref{app:equality}). The cumulative bound assumes fixed, known GP priors and noise variance and uses the first query in each nonempty batch. OPL-EI has a posterior tolerance bound for individual comparisons.

The additive error is scale dependent. The engineering experiments fix GP hyperparameters using data from the full discretized domain, which would be unavailable before a strictly online experiment. The baseline acquisitions evaluate coupled queries, so the comparisons reflect both the acquisition and the evaluation protocol (Section~\ref{sec:experiment}).



\section{Conclusion}

Optimistic predicate logic links Pareto-set verification to query selection by identifying which objective comparison determines the acquisition score. The availability mask allows queries to use independent evaluation resources concurrently. Under the stated GP and no-ties assumptions, the posterior uncertainty at the first query of each batch bounds the root score used to assess the candidate set. In the benchmark runs, OPL-EI had a lower reported mean error than OPL-CB on Beam at the last plotted round, and OPL-CB had a lower reported mean error on Vehicle. The cumulative result leaves open how much the remaining queries in a batch contribute to reducing the root score.

\clearpage


\bibliographystyle{plainnat}
\bibliography{main}

@article{zuluaga16,
  author  = "M. Zuluaga and A. Krause and M. P{\"u}schel",
  title   = "{{$\epsilon$}-PAL}: {An} active learning approach to the multi-objective optimization problem",
  journal = {Journal of Machine Learning Research},
  year    = {2016},
  volume  = {17},
  number  = {104},
  pages   = {1--32},
  url     = {https://www.jmlr.org/papers/v17/15-047.html}
}

@inproceedings{suzuki2020multi,
  title="Multi-objective {Bayesian} optimization using {Pareto}-frontier entropy",
  author="S. Suzuki and S. Takeno and T. Tamura and K. Shitara and M. Karasuyama",
  booktitle="International conference on machine learning",
  pages={9279--9288},
  year={2020},
  organization={PMLR}
}

@inproceedings{daulton2023hypervolume,
  title="Hypervolume knowledge gradient: a lookahead approach for multi-objective {Bayesian} optimization with partial information",
  author="S. Daulton and M. Balandat and E. Bakshy",
  booktitle={International Conference on Machine Learning},
  pages={7167--7204},
  year={2023},
  organization={PMLR}
}

@article{daulton2020differentiable,
  title="Differentiable expected hypervolume improvement for parallel multi-objective {Bayesian} optimization",
  author="S. Daulton and M. Balandat and E. Bakshy",
  journal={Advances in Neural Information Processing Systems},
  volume={33},
  pages={9851--9864},
  year={2020}
}

@inproceedings{inatsu2024bounding,
  title="Bounding Box-based multi-objective {Bayesian} optimization of risk measures under input uncertainty",
  author="Y. Inatsu and S. Takeno and H. Hanada and K. Iwata and I. Takeuchi",
  booktitle={International Conference on Artificial Intelligence and Statistics},
  pages={4564--4572},
  year={2024},
  organization={PMLR}
}

@article{belakaria2019max,
  title="Max-value entropy search for multi-objective {Bayesian} optimization",
  author="S. Belakaria and A. Deshwal and J. R. Doppa",
  journal={Advances in neural information processing systems},
  volume={32},
  year={2019}
}

@inproceedings{belakaria2020uncertainty,
  title="Uncertainty-aware search framework for multi-objective {Bayesian} optimization",
  author="S. Belakaria and A. Deshwal and N. K. Jayakodi and J. R. Doppa",
  booktitle={Proceedings of the AAAI Conference on Artificial Intelligence},
  volume={34},
  pages={10044--10052},
  doi={10.1609/aaai.v34i06.6561},
  year={2020}
}

@article{knowles2006parego,
  title="{ParEGO}: {A} hybrid algorithm with on-line landscape approximation for expensive multiobjective optimization problems",
  author="J. Knowles",
  journal={IEEE transactions on evolutionary computation},
  volume={10},
  number={1},
  pages={50--66},
  year={2006},
  publisher={IEEE}
}

@techreport{emmerich2008computation,
  title="The computation of the expected improvement in dominated hypervolume of {Pareto} front approximations",
  author="M. Emmerich and A. Deutz and J.-W. Klinkenberg",
  institution={Leiden Institute of Advanced Computer Science, Leiden University},
  number={LIACS-TR 9-2008},
  year={2008},
  url={https://liacs.leidenuniv.nl/~emmerichmtm/moda/material/TR-ExI.pdf}
}

@inproceedings{hernandez2016predictive,
  title="Predictive entropy search for multi-objective {Bayesian} optimization",
  author="D. Hern{\'a}ndez-Lobato and J. Hern{\'a}ndez-Lobato and A. Shah and R. Adams",
  booktitle={International conference on machine learning},
  pages={1492--1501},
  year={2016},
  organization={PMLR}
}

@inproceedings{zuluaga2013active,
  title="Active learning for multi-objective optimization",
  author="M. Zuluaga and G. Sergent and A. Krause and M. P{\"u}schel",
  booktitle={International conference on machine learning},
  pages={462--470},
  year={2013},
  organization={PMLR}
}

@article{yang2019efficient,
  title="Efficient computation of expected hypervolume improvement using box decomposition algorithms",
  author="K. Yang and M. Emmerich and A. Deutz and T. B{\"a}ck",
  journal={Journal of Global Optimization},
  volume={75},
  pages={3--34},
  year={2019},
  publisher={Springer}
}

@inproceedings{zhang2020random,
  title="Random hypervolume scalarizations for provable multi-objective black box optimization",
  author="R. Zhang and D. Golovin",
  booktitle={International conference on machine learning},
  pages={11096--11105},
  year={2020},
  organization={PMLR}
}

@book{rasmussen06,
  title = "Gaussian processes for machine learning",
  author = "C. E. Rasmussen and C. K. I. Williams",
  year = 2006,
  publisher = "MIT Press"
}

@inproceedings{gotovos2013active,
  title     = "Active learning for level set estimation",
  author    = "A. Gotovos and N. Casati and G. Hitz and A. Krause",
  booktitle = "Proceedings of the Twenty-Third International Joint Conference on Artificial Intelligence",
  pages     = {1344--1349},
  year      = {2013}
}

@article{tanabe2020easy,
  title="An easy-to-use real-world multi-objective optimization problem suite",
  author="R. Tanabe and H. Ishibuchi",
  journal={Applied Soft Computing},
  volume={89},
  pages={106078},
  year={2020},
  publisher={Elsevier}
}

@article{tu2022joint,
  title="Joint entropy search for multi-objective {Bayesian} optimization",
  author="B. Tu and A. Gandy and N. Kantas and B. Shafei",
  journal={Advances in Neural Information Processing Systems},
  volume={35},
  pages={9922--9938},
  year={2022}
}

@inproceedings{binois2024,
  author="M. Binois and J. Branke and J. Fieldsend and R. C. Purshouse",
  title="Decoupled design of experiments for expensive multi-objective problems",
  booktitle="Learning and Intelligent Optimization",
  year="2025",
  pages="37--50"
}

@article{barracosa2022bayesian,
  title="{Bayesian} multi-objective optimization for stochastic simulators: an extension of the {Pareto} active learning method",
  author="B. Barracosa and J. Bect and H. Dutrieux Baraffe and J. Morin and J. Fournel and E. V{\'a}zquez",
  journal={arXiv preprint arXiv:2207.03842},
  year={2022}
}

\onecolumn

\newpage
\appendix

\section{Knowledge Set of an Optimistic Estimate}
\label{app:knowledgeset}

\begin{proof}[Verification of Definition~\ref{def:knowledgeset}]
Every input in~$\mcl{K}(\estitrue{\predip})$ has~$\estitrue{\predip}(\bz)=0$. Equation~\eqref{eq:optdefcontra} then gives~$\predip(\bz)=0$, so the estimate equals the predicate on that set.
\end{proof}

\section{Closure of Optimistic Estimates under Conjunction}
\label{app:closedconjunction}

\begin{proof}[Proof of Lemma~\ref{lemma:closedconjunction}]
If~$\predip(\bz)=1$, both estimates equal one by Definition~\ref{def:optimism}, so their conjunction equals one. The conjunction equals zero exactly where at least one estimate equals zero. Its knowledge set is therefore the union of their knowledge sets.
\end{proof}

\section{Construction of Optimistic Estimates}
\label{app:optestconstruct}

\begin{proof}[Proof of Lemma~\ref{lemma:constructoptimisticest}]
By~\eqref{eq:optmeasurecond2},~$\optimeasuretrue{\predip}(\bz)=0$ implies~$\predip(\bz)=0$. Its contrapositive and the nonnegative score domain yield~$\predip(\bz)=1\Rightarrow\optimeasuretrue{\predip}(\bz)>0$, which is the condition in~\eqref{eq:optdef1} for~$\estitrue{\predip}$. Exchanging the two signs proves the result for~$\estifalse{\predip}$.
\end{proof}

\section{Propagation of Verification Scores}
\label{app:forward}

\begin{proof}[Proof of Lemma~\ref{lemma:forwardregret}]
For a conjunction with at least one child, a zero positive score implies that every child's positive score is zero. Every child is true and every negative score is infinite, so the conjunction is true and its negative score is infinite. A zero negative score implies that at least one child has a zero negative score. This child is false and has an infinite positive score. Thus the conjunction is false and its positive score is infinite. The empty conjunction has the score pair~$(0,\infty)$ by the empty-gate conventions and is true. Duality gives the corresponding result for a disjunction.
\end{proof}

\section{Residual Scores Under Binary Availability Masks}
\label{app:residual}

For the numerical recursion, retain a Boolean eligibility indicator along with each node value. This indicator is necessary because a minimum gate can have an eligible child with score~$\infty$, which is also the neutral value of that gate.

\begin{lemma}[Residual-score recursion]
\label{lemma:residual}
Fix~$t$ and~$b$. At an unresolved leaf, set its eligibility indicator to its availability mask and supply its ordinary score when eligible. At an unresolved internal node, take the logical disjunction of the child eligibility indicators and evaluate the ordinary numerical gate, assigning each ineligible child the gate's neutral value~$0$ for a maximum and~$\infty$ for a minimum. Verified and refuted nodes are ineligible in either case. Then the computed value at every eligible node equals~$A_{t,b}(\psi)$. The actionable score at an ineligible node is~$0$ if verified and~$\bot$ otherwise.
\end{lemma}

\begin{proof}
At a leaf the recursion gives~\eqref{eq:actionable-leaf}. At an unresolved gate, adjoining its neutral value leaves the extremum of a nonempty eligible set unchanged. The eligibility indicator records whether that set is nonempty. Induction over the tree proves the recursion. The rules for verified and refuted nodes follow directly from their ordinary scores.
\end{proof}

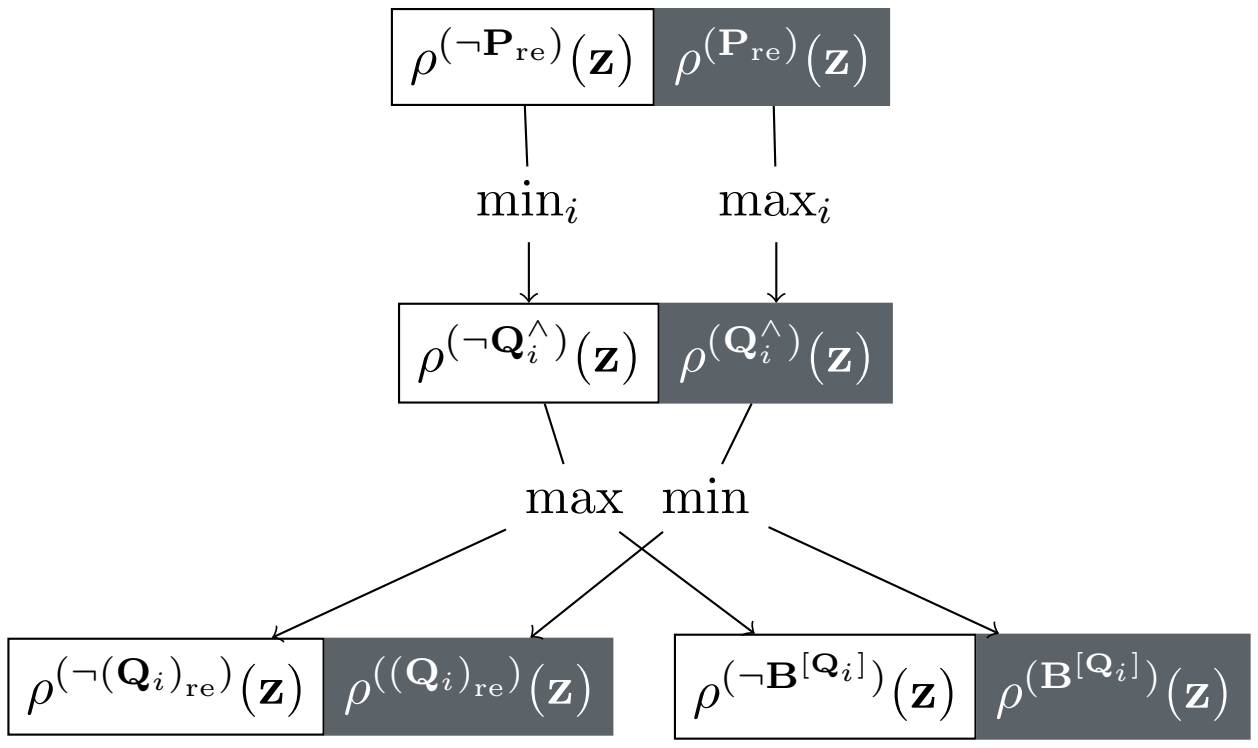
\begin{figure}
\centering
\begin{tikzpicture}[node distance=0.4cm]
\node[draw] (prediq) {$\optimeasuretrue{\respredi{(\prediq_i)}}(\bz)$};
\node[draw, gray, fill=gray, right=of prediq, xshift=-0.4cm] (negprediq) {\textcolor{white}{$\optimeasurefalse{\respredi{(\prediq_i)}}(\bz)$}};

\node[draw, right=of negprediq] (prediblckq) {$\optimeasuretrue{\blockpredi{\prediq_i}}(\bz)$};
\node[draw, gray, fill=gray, right=of prediblckq, xshift=-0.4cm] (negprediblckq) {\textcolor{white}{$\optimeasurefalse{\blockpredi{\prediq_i}}(\bz)$}};

\node[text height=0.2cm, above=of prediq, xshift=2.7cm, yshift=0.3cm] (min) {$\max$};
\node[text height=0.2cm, right=of min, xshift=-0.4cm] (max) {$\min$};

\draw[->, black] (min) edge (prediq)
                 (min) edge (prediblckq);

\draw[->, black] (max) edge (negprediq)
                 (max) edge (negprediblckq);

\node[draw, above=of min, xshift=-0.3cm] (tildeprediq) {$\optimeasuretrue{\prediq^\wedge_i}(\bz)$};
\node[draw, gray, fill=gray, right=of tildeprediq, xshift=-0.4cm] (negtildeprediq) {\textcolor{white}{$\optimeasurefalse{\prediq^\wedge_i}(\bz)$}};

\draw[-, black] (negtildeprediq) edge (max)
                (tildeprediq) edge (min);

\node[text height=0.2cm, above=of tildeprediq] (maxi) {$\min_i$};
\node[text height=0.2cm, above=of negtildeprediq] (mini) {$\max_i$};

\draw[->, black] (maxi) edge (tildeprediq)
                 (mini) edge (negtildeprediq);

\node[draw, above=of maxi, xshift=-0.04cm] (pres) {$\optimeasuretrue{\respredi{\predip}}(\bz)$};
\node[draw, gray, fill=gray, right=of pres, xshift=-0.4cm] (negpres) {\textcolor{white}{$\optimeasurefalse{\respredi{\predip}}(\bz)$}};

\draw[-, black] (pres) edge (maxi)
                (negpres) edge (mini);
\end{tikzpicture}
\caption{Neutral replacement at a conjunction. The indicator~$\blockpredi{\prediq_i}(\bz)$ equals one for a child selected for replacement. The disjunction with that indicator yields the neutral constant true at the replaced child.}
\label{fig:blocktree}
\end{figure}

A related construction replaces unresolved formula occurrences with neutral Boolean constants, which changes the formula used in this calculation. Figure~\ref{fig:blocktree} shows this replacement at a conjunction. The following statement describes when a certificate of the original formula also certifies this residual predicate.

\begin{corollary}[Preservation of an existing certificate]
\label{corollary:zeroresidual}
Suppose the ordinary scores satisfy Definition~\ref{def:regret}. Replace any collection of unresolved child occurrences in the predicate tree by the neutral constant of each parent gate. For all remaining nodes, recompute both residual scores from the retained leaf scores and the scores of these constants. If an original node has a zero score for a sign and remains in the tree, its residual has a zero score for the same sign and agrees with its original truth value.
\end{corollary}

\begin{proof}
At a retained leaf the scores are unchanged. Consider a conjunction. A zero positive score requires a zero positive score at every child. Those children cannot be replaced because they are resolved, and they retain their zero scores by induction. A zero negative score at a conjunction requires a child with zero negative score. That child is also resolved and preserves its zero score. The disjunction cases follow by exchanging the signs and gates. Since the original and residual predicates are certified in the same direction, they have the same truth value at the node.
\end{proof}

The mask calculation identifies a path in the tree. It need not identify a set of measurements sufficient to determine the root truth value. Consider~$(p\wedge q_1)\vee(\neg p\wedge q_2)$ with all atoms unresolved and only~$p$ measurable. The recursion finds a path to~$p$ in either branch. Even if the measurement determines~$p$, the truth value of the root still depends on~$q_1$ or~$q_2$.

\section{Agreement of the Two Passes Under Full Availability}
\label{app:blocktree}

\begin{proof}[Proof of Remark~\ref{remark:backtrack2}]
Assume all leaves are available. We first show that at every unresolved node~$A_{t,1}(\psi)=V_t(\psi)$, including when that score is infinite. This holds at a leaf by~\eqref{eq:actionable-leaf}. An unresolved conjunction has no refuted child, because a refuted child would certify its negation. It has at least one unresolved child, because if every child were verified, the conjunction would also be verified. The actionable maximum thus drops only zeros, and the remaining children have their ordinary scores by induction. An unresolved disjunction has no verified child and has at least one unresolved child. Its refuted children have infinite positive scores by Definition~\ref{def:regret} and their deletion preserves the minimum. Induction proves the score equality.

On a critical path for a finite positive ordinary root score, every selected node has that same score. A verified node has score zero and a refuted node has score infinity. Hence every maximizing or minimizing child tied at the attained finite positive score is unresolved, remains eligible, and retains its score. The two passes therefore admit the same critical paths and the same trace when they use the same tie rule.
\end{proof}

\section{Objective Ties and Pareto-Set Identification}
\label{app:equality}

For distinct inputs, objective ties affect the distinction between three relations:
\begin{align}
\bfu(\bx)\succeq\bfu(\bx')
&\quad\Longleftrightarrow\quad \forall f\in\mcl{F},\ f(\bx)\ge f(\bx'),\nonumber\\
\bfu(\bx)\succ_\circ\bfu(\bx')
&\quad\Longleftrightarrow\quad \bfu(\bx)\succeq\bfu(\bx')\ \wedge\ \bfu(\bx)\ne\bfu(\bx'),\label{eq:usualdom}\\
\bfu(\bx)\succ\bfu(\bx')
&\quad\Longleftrightarrow\quad \forall f\in\mcl{F},\ f(\bx)> f(\bx').\nonumber
\end{align}
The corresponding sets of inputs with no distinct dominating competitor satisfy
$\mcl{P}^-\subseteq\mcl{P}^\circ\subseteq\mcl{P}^+=\mcl{P}^*$, in the order listed above.
Duplicated objective vectors may exclude all corresponding inputs from~$\mcl{P}^-$, while conventional Pareto dominance retains them if their common vector is maximal.

\textbf{Signed Comparisons.}
The certificate~\eqref{eq:supset} remains an exact set identity if its negations retain their logical meaning. For selected-point validity and domain coverage, respectively, its conditions become
\begin{align*}
&\forall\bx\in\estipar_t,\ \forall\bx'\in\mcl{X}\setminus\{\bx\},\ \exists f\in\mcl{F},\ f(\bx')\le f(\bx),\\
&\forall\bx\in\mcl{X}\setminus\estipar_t,\ \exists\bx'\in\estipar_t,\ \forall f\in\mcl{F},\ f(\bx)<f(\bx').
\end{align*}
The selected-point validity branch uses the weak comparison
$f(\bx')\le f(\bx)\Longleftrightarrow\neg\predilt(f,\bx,\bx')$.
The coverage branch uses the strict comparison~$\predilt(f,\bx,\bx')$.
When ties are allowed, reversing the arguments of~$\predilt$ does not implement its negation. The UCB endpoint interpretation in Appendix~\ref{app:ucbei} uses Assumption~\ref{assumption:noties}. With a tied objective and touching intervals, its zero condition can hold even though the required strict comparison is false.

\textbf{Zero Additive Error.}
At zero tolerance the deterministic error in Lemma~\ref{lemma:perform} retains the selected-point validity condition and uses weak componentwise coverage for excluded inputs.
Equivalently, a set of zero error lies inside~$\mcl{P}^*$ and includes a representative of every distinct maximal objective vector under conventional Pareto dominance. For necessity, any maximal vector that lacks a selected representative has an excluded design that no selected design can weakly cover. For sufficiency, on a finite domain every objective vector is weakly covered by a maximal vector and hence by its representative.
For example, take two designs~$a,b$ with vectors~$(1,1)$ and~$(1,0)$. Then~$\mcl{P}^*=\{a,b\}$ and~$\mcl{P}^\circ=\{a\}$. Both~$\{a\}$ and~$\{a,b\}$ have zero additive error. The strict coverage condition fails for~$\{a\}$ because~$a$ ties~$b$ in the first objective. With confidence intervals~$[1,2]$ for~$a$ and~$[0,1]$ for~$b$ on that objective, and point intervals on the second, the UCB root for~$\{a\}$ is nevertheless zero. The deterministic error and the UCB score therefore require separate interpretations at ties.

\section{VY-Tree Representation of Multi-Objective Bayesian Optimization}

\subsection{Pareto-Set Coverage Predicate}
\label{app:paretosubset}

For any~$\estipar\subseteq\mcl{X}$, coverage holds if and only if~$\estipar$ contains~$\mcl{P}^*$:
\[
\estipar\supseteq\mcl{P}^* \quad\Longleftrightarrow\quad
\forall\bx\in\mcl{X}\setminus\estipar,\ \neg\predipar(\bx,\estipar).
\]
\begin{proof}
If~$\estipar$ contains~$\mcl{P}^*$, an excluded design~$\bx$ has a strictly componentwise dominating competitor. Following that relation must terminate at a nondominated design, since~$\mcl{X}$ is finite and strict componentwise dominance is transitive and irreflexive. The final design belongs to~$\estipar$ and strictly dominates~$\bx$ by transitivity. Conversely, if every excluded design has a strictly dominating competitor in~$\estipar$, every member of~$\mcl{P}^*$ belongs to~$\estipar$.
\end{proof}

\subsection{VY-Tree Representation of the Pareto-Set Certificate}
\label{app:mobotree}

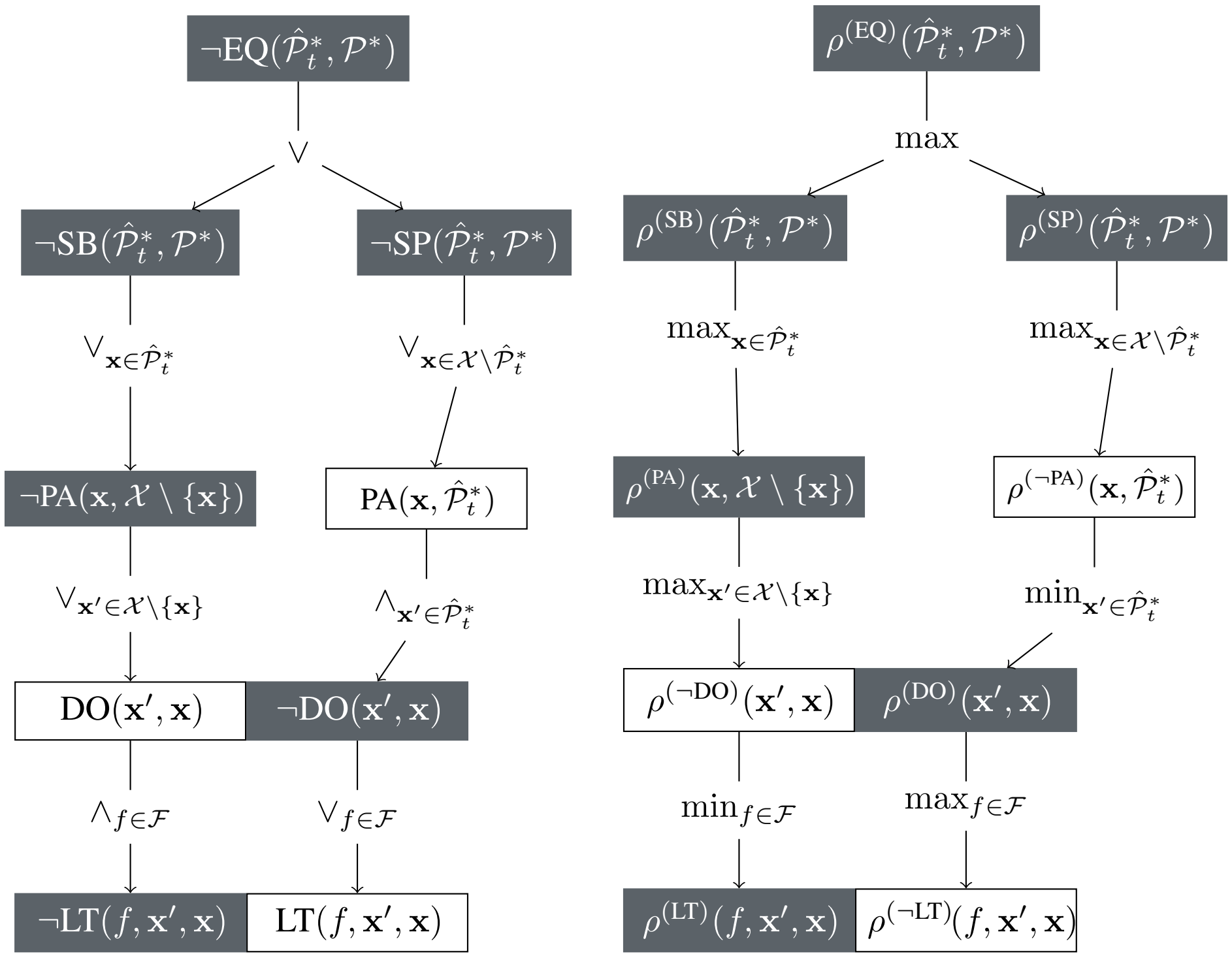
\begin{figure}
\centering
\begin{tabular}{@{}cc@{}}
\begin{tikzpicture}[node distance=0.5cm]
\node[draw,gray,fill=gray] (equal) {\textcolor{white}{$\neg \predieq(\estipar_t, \mcl{P}^*)$}};

\node[] (wedge) [below=of equal] {$\vee$};

\node[draw,gray,fill=gray] (subset) [below left=of wedge] {\textcolor{white}{$\neg \predisubset(\estipar_t, \mcl{P}^*)$}};

\node[] (subset2pareto) [below =of subset] {$\vee_{\bx \in \estipar_t}$};

\node[draw,gray,fill=gray] (pareto) [below =of wedge, yshift=-2.5cm, xshift=-1.7cm, text width=2.3cm, align=center] {\small{\textcolor{white}{$\neg \predipar(\bx, \mcl{X}\setminus \{\bx\})$}}};

\path[-] (subset) edge (subset2pareto);
\path[->] (subset2pareto) edge (pareto);

\node[] (pareto2negsucc) [below =of pareto] {$\vee_{\bx' \in \mcl{X} \setminus \{\bx\}}$};

\node[draw,black,fill=white] (negsucc) [below =of pareto2negsucc, text width=2.1cm, align=center] {$\predisucc(\bx',\bx)$};

\path[-] (pareto) edge (pareto2negsucc);
\path[->] (pareto2negsucc) edge (negsucc);

\node[] (negsucc2lt) [below =of negsucc] {$\wedge_{f \in \mcl{F}}$};

\node[draw,gray,fill=gray] (lt) [below =of negsucc2lt, text width=2.1cm, align=center] {\textcolor{white}{$\neg \predilt(f,\bx',\bx)$}};

\path[-] (negsucc) edge (negsucc2lt);
\path[->] (negsucc2lt) edge (lt);


\node[draw,gray,fill=gray] (supset) [below right=of wedge] {\textcolor{white}{$\neg \predisupset(\estipar_t, \mcl{P}^*)$}};

\node[] (supset2nonpareto) [below =of supset] {$\vee_{\bx \in \mcl{X} \setminus \estipar_t}$};

\node[draw] (negpareto) [right =of pareto, xshift=0.2cm, text width=1.8cm, align=center] {\small{$\predipar(\bx, \estipar_t)$}};

\path[-] (supset) edge (supset2nonpareto);
\path[->] (supset2nonpareto) edge (negpareto);

\node[] (negpareto2succ) [below =of negpareto] {$\wedge_{\bx' \in \estipar_t}$};

\node[draw,gray,fill=gray] (succ) [right =of negsucc,xshift=-0.5cm, text width=2.0cm, align=center] {\textcolor{white}{$\neg \predisucc(\bx',\bx)$}};

\path[-] (negpareto) edge (negpareto2succ);
\path[->] (negpareto2succ) edge (succ);

\node[] (succ2gt) [below =of succ] {$\vee_{f \in \mcl{F}}$};

\node[draw] (gt) [right =of lt,xshift=-0.5cm, text width=2.0cm, align=center] {$\predilt(f,\bx',\bx)$};

\path[-] (succ) edge (succ2gt);
\path[->] (succ2gt) edge (gt);

\path[-] (equal) edge (wedge);
 \path[->] (wedge) edge (subset)
          (wedge) edge (supset);

\end{tikzpicture}
&
\begin{tikzpicture}[node distance=0.5cm]
\node[draw,gray,fill=gray] (equal) {\textcolor{white}{$\optimeasurefalse{\predieq} (\estipar_t, \mcl{P}^*)$}};

\node[] (wedge) [below=of equal] {$\max$};

\node[draw,gray,fill=gray] (subset) [below left=of wedge] {\textcolor{white}{$\optimeasurefalse{\predisubset} (\estipar_t, \mcl{P}^*)$}};

\node[] (subset2pareto) [below =of subset] {$\max_{\bx \in \estipar_t}$};

\node[draw,gray,fill=gray] (pareto) [below =of wedge, yshift=-2.5cm, xshift=-1.9cm, text width=2.3cm, align=center] {\textcolor{white}{\small{$\optimeasurefalse{\predipar} (\bx, \mcl{X} \setminus \{\bx\})$}}};

\path[-] (subset) edge (subset2pareto);
\path[->] (subset2pareto) edge (pareto);

\node[] (pareto2negsucc) [below =of pareto] {$\max_{\bx' \in \mcl{X} \setminus \{\bx\}}$};

\node[draw,black,fill=white] (negsucc) [below =of pareto2negsucc, text width=2.1cm, align=center] {$\optimeasuretrue{\predisucc}(\bx',\bx)$};

\path[-] (pareto) edge (pareto2negsucc);
\path[->] (pareto2negsucc) edge (negsucc);

\node[] (negsucc2lt) [below =of negsucc] {$\min_{f \in \mcl{F}}$};

\node[draw,gray,fill=gray] (lt) [below =of negsucc2lt, text width=2.1cm, align=center] {\textcolor{white}{$\optimeasurefalse{\predilt}(f,\bx',\bx)$}};

\path[-] (negsucc) edge (negsucc2lt);
\path[->] (negsucc2lt) edge (lt);


\node[draw,gray,fill=gray] (supset) [below right=of wedge] {\textcolor{white}{$\optimeasurefalse{\predisupset} (\estipar_t, \mcl{P}^*)$}};

\node[] (supset2nonpareto) [below =of supset] {$\max_{\bx \in \mcl{X} \setminus \estipar_t}$};

\node[draw] (negpareto) [right =of pareto, xshift=0.8cm, text width=1.8cm, align=center] {\small{$\optimeasuretrue{\predipar} (\bx, \estipar_t)$}};

\path[-] (supset) edge (supset2nonpareto);
\path[->] (supset2nonpareto) edge (negpareto);

\node[] (negpareto2succ) [below =of negpareto] {$\min_{\bx' \in \estipar_t}$};

\node[draw,gray,fill=gray] (succ) [right =of negsucc,xshift=-0.5cm, text width=2.0cm, align=center] {\textcolor{white}{$\optimeasurefalse{\predisucc}(\bx',\bx)$}};

\path[-] (negpareto) edge (negpareto2succ);
\path[->] (negpareto2succ) edge (succ);

\node[] (succ2gt) [below =of succ] {$\max_{f \in \mcl{F}}$};

\node[draw] (gt) [right =of lt,xshift=-0.5cm, text width=2.0cm, align=center] {$\optimeasuretrue{\predilt}\hspace{-0.5mm}(f,\bx',\bx)$};

\path[-] (succ) edge (succ2gt);
\path[->] (succ2gt) edge (gt);

\path[-] (equal) edge (wedge);
 \path[->] (wedge) edge (subset)
          (wedge) edge (supset);

\end{tikzpicture}
\\
(a) Predicate tree
&
(b) VY-tree
\end{tabular}
\caption{Each tree has a selected-point validity branch on the left and a domain coverage branch on the right. Each leaf compares two distinct inputs on one objective.}
\label{fig:moboregrettree}
\end{figure}

Figure~\ref{fig:moboregrettree} gives the predicate and score trees for~$\Phi_t^{\mathrm{MOBO}}$.
Table~\ref{table:defpred} defines the predicates. The comparison leaves involve distinct inputs and the signs below the dominance nodes indicate which literal must be verified.

\begin{table}
\centering
\caption{Definitions of predicates}
\label{table:defpred}
\begin{tabular}{ll}
\toprule
Predicate & Definition\\
\midrule
$\predilt(f,\bx,\bx')$ &~$f(\bx) < f(\bx')$ \\
$\predisucc(\bx, \bx')$ &~$\bfu(\bx) \succ \bfu(\bx')$ \\
$\predipar(\bx, \mcl{S})$ &~$\forall \bx' \in \mcl{S},\ \bfu(\bx') \not\succ \bfu(\bx)$ \\
$\neg \predipar(\bx, \mcl{S})$ &~$\exists \bx' \in \mcl{S},\ \bfu(\bx') \succ \bfu(\bx)$ \\
$\predisubset(\mcl{A}, \mcl{B})$ &~$\mcl{A} \subseteq \mcl{B}$\\
$\predisupset(\mcl{A}, \mcl{B})$ &~$\mcl{A} \supseteq \mcl{B}$\\
$\predieq(\mcl{A}, \mcl{B})$ &~$\mcl{A} = \mcl{B}$\\
\bottomrule
\end{tabular}
\end{table}

\section{Critical-Leaf Selection for Concurrent Queries}
\label{app:mdecoupled}

Algorithm~\ref{algo:getleaf} applies the one-sided verification rule by default. The optional resolution rule first checks whether either signed branch is certified, then traces an available path for one of the remaining signed goals.

\begin{algorithm}[H]
  \caption{Critical-leaf selection}
  \label{algo:getleaf}
\begin{algorithmic}[1]
  \STATE \textbf{Input} Root certificate~$\Phi_t$, ordinary scores~$V_t$, actionable scores~$A_{t,b}$, and optional resolution mode.
  \STATE Set the candidate root branches to~$\{\Phi_t\}$.
  \IF{resolution mode is enabled}
    \IF{$R_t(\Phi_t)=0$}
      \STATE \textbf{return}~$\varnothing$
    \ENDIF
    \STATE Add~$\neg\Phi_t$ to the candidate root branches.
  \ENDIF
  \STATE Retain only branches with actionable scores in~$(0,\infty]$.
  \IF{no candidate branch remains}
    \STATE \textbf{return}~$\varnothing$
  \ENDIF
  \STATE Start at a remaining branch with minimum actionable score.
  \WHILE{the current node is not an atomic literal}
    \STATE Retain children with actionable scores in~$(0,\infty]$.
    \STATE Follow a retained child attaining the gate's extremum: $\argmax$ for conjunction and $\argmin$ for disjunction.
  \ENDWHILE
  \STATE \textbf{return} the current atomic literal~$\ell_{t,b}$.
\end{algorithmic}
\end{algorithm}

\section{Verification Properties of UCB and EI Scores}
\label{app:ucbei}

\textbf{UCB Endpoint Conditions and Error Bound.}
Work on the simultaneous confidence event~\eqref{eq:confevent} and fix a comparison~$\ell=\predilt(f,\bx,\bx')$ with distinct inputs.
If~$V_t^\ucb(\ell)=0$, then~$u_{f,t}(\bx)\le l_{f,t}(\bx')$, so~$f(\bx)\le f(\bx')$. By Assumption~\ref{assumption:noties}, the strict literal holds. The reversed comparison takes the infinite branch of~\eqref{eq:leafoptimeasure}, giving~$V_t^\ucb(\neg\ell)=\infty$. Exchanging the inputs proves the other implication of Definition~\ref{def:regret}.

The confidence event also gives
$u_{f,t}(\bx)-l_{f,t}(\bx')\ge f(\bx)-f(\bx')$.
In the finite branch of~\eqref{eq:leafoptimeasure}, clipping both sides at zero gives a leaf bound. The bound also holds in the infinite branch. Since all minima and maxima in the numerical tree preserve this inequality, we have, simultaneously for every~$t$ and every nonempty estimate~$\estipar\subseteq\mcl{X}$,
\[
\optimeasurefalse{\predieq}_\star(\estipar,\mcl{P}^*)
\le \optimeasurefalse{\predieq}_{\ucb,t}(\estipar,\mcl{P}^*).
\]
This numerical bound on the same two trees does not require the exact strict-comparison interpretation at ties.

\textbf{Posterior Tolerance Bound for EI.}
For a fixed comparison, let~$D=f(\bx)-f(\bx')$.
Under the posterior at iteration~$t$, Markov's inequality gives, for every~$\tau>0$,
\[
\Pr_t(D\ge\tau)=\Pr_t([D]_+\ge\tau)
\le \frac{\mbb{E}_t[[D]_+]}{\tau}.
\]
Consequently, an EI score at most~$\alpha\tau$ bounds the posterior probability of a violation of size~$\tau$ or greater by~$\alpha$. This is a statement about one comparison under its current posterior. The exact ordering probability can still be one half when the score is arbitrarily small. For example, $D\sim\mcl{N}(0,s^2)$ has~$\mbb{E}_t[[D]_+]=s/\sqrt{2\pi}$ and~$\Pr_t(D>0)=1/2$ for every~$s>0$.

\section{Confidence Bounds for Comparison and Threshold Literals}
\label{app:leafregret}

On the confidence event, the difference~$D=f(\bx)-f(\bx')$ lies in the closed interval
\[
[L,U]=[l_{f,t}(\bx)-u_{f,t}(\bx'),\ u_{f,t}(\bx)-l_{f,t}(\bx')].
\]
For the goal~$D<0$, if~$L\ge0$, the score is infinite. If~$L<0$, the maximum of~$[d]_+$ over~$d\in[L,U]$ is~$[U]_+$. These two cases give~\eqref{eq:leafoptimeasure}, including degenerate intervals. On the no-ties event,~$U=0$ in the finite branch verifies~$D<0$ because the actual difference cannot equal zero.

A strict threshold literal can instead retain the exact negation directly. For~$\predilta(z,a)\triangleq\mbbm{1}_{z<a}$ and a closed interval~$[l,u]$ containing~$z$, use the score pair
\[
\left(V(\predilta(z,a)),V(\neg\predilta(z,a))\right)=
\begin{cases}
(0,\infty), & u<a,\\
(\infty,0), & l\ge a,\\
(u-l,u-l), & l<a\le u.
\end{cases}
\]
In the third case, both~$z<a$ and~$z\ge a$ remain possible. The width is positive, so neither score certifies the literal. This construction applies to~$c(\bx)<0$ in Appendix~\ref{app:cmobo}, including intervals touching~$0$.

\section{Proof of the Cumulative UCB Certificate-Score Bound}
\label{app:cumregret}

\begin{lemma}[Finite UCB Root and First-Query Scores]
\label{lemma:finiteucbsource}
Under Assumption~\ref{assumption:noties} and on the event in~\eqref{eq:confevent}, the UCB root score of the posterior-mean Pareto set is finite. When Algorithm~\ref{algo:mdecoupledshort} returns a nonempty batch, its first selected leaf has that same score.
\end{lemma}

\begin{proof}
Consider first~$\bx\in\estipar_t$ and~$\bx'\neq\bx$. Because~$\bx$ is not strictly componentwise dominated by~$\bx'$ under the posterior means, there exists~$f\in\mcl{F}$ such that~$\mu_{f,t}(\bx')\le\mu_{f,t}(\bx)$. Consequently,
\[
l_{f,t}(\bx')\le\mu_{f,t}(\bx')\le\mu_{f,t}(\bx)\le u_{f,t}(\bx).
\]
Equality between the two outer endpoints would force both posterior widths to be zero and the two posterior means to be equal. On the confidence event, this would imply~$f(\bx')=f(\bx)$, contradicting Assumption~\ref{assumption:noties}. Hence~$l_{f,t}(\bx')<u_{f,t}(\bx)$, so at least one child of the corresponding minimum over objectives has finite UCB score.

Now consider~$\bx\notin\estipar_t$. Since the domain is finite, some~$\bx'\in\estipar_t$ strictly componentwise dominates~$\bx$ under the posterior means. Thus~$\mu_{f,t}(\bx)<\mu_{f,t}(\bx')$ for every~$f$, which implies~$l_{f,t}(\bx)<u_{f,t}(\bx')$ and makes every required leaf score for this witness finite. Max--min propagation therefore gives a finite root score. When the batch is nonempty, the root score is positive and all objectives are available for the first query. The first traced leaf therefore attains the root score.
\end{proof}

\begin{lemma}[Instantaneous UCB Root-Score Bound]
\label{lemma:ucbinst}
Assume the conditions of Lemma~\ref{lemma:finiteucbsource} and that the batch at iteration~$t$ is nonempty. Then
\begin{align}
\optimeasurefalse{\predieq}_{\ucb,t}(\estipar_t, \mcl{P}^*) &\le 4 \beta_t^{1/2} \sigma_{f_t,t}(\bx_t)
\label{eq:ucbinst}
\end{align}
where~$(f_t,\bx_t)$ is the first query in the batch.
\end{lemma}

\begin{proof}

Let~$(f_t,\bx^\prime_t,\bx^{\prime\prime}_t)$ name the leaf selected for the first query, with inputs ordered as in~\eqref{eq:leafoptimeasure}. Lemma~\ref{lemma:finiteucbsource} gives
\begin{align*}
\optimeasurefalse{\predieq}_{\ucb,t}(\estipar_t, \mcl{P}^*) = \optimeasurefalse{\predilt}_{\ucb,t}(f_t,\bx^\prime_t,\bx^{\prime\prime}_t)\ .
\end{align*}
By Lemma~\ref{lemma:finiteucbsource}, the source leaf is in the finite branch of~\eqref{eq:leafoptimeasure}, so
\[
l_{f_t,t}(\bx^\prime_t)<u_{f_t,t}(\bx^{\prime\prime}_t).
\]
Equivalently,
\[
\mu_{f_t,t}(\bx^\prime_t)-\mu_{f_t,t}(\bx^{\prime\prime}_t)
<\beta_t^{1/2}\!\left(
\sigma_{f_t,t}(\bx^\prime_t)+\sigma_{f_t,t}(\bx^{\prime\prime}_t)
\right).
\]
It follows that
\begin{align*}
\optimeasurefalse{\predieq}_{\ucb,t}(\estipar_t,\mcl{P}^*)
&=\max\!\left\{0,
\mu_{f_t,t}(\bx^\prime_t)-\mu_{f_t,t}(\bx^{\prime\prime}_t)
+\beta_t^{1/2}\!\left(
\sigma_{f_t,t}(\bx^\prime_t)+\sigma_{f_t,t}(\bx^{\prime\prime}_t)
\right)\right\}\\
&\le 2\beta_t^{1/2}\!\left(
\sigma_{f_t,t}(\bx^\prime_t)+\sigma_{f_t,t}(\bx^{\prime\prime}_t)
\right)\\
&\le4\beta_t^{1/2}\sigma_{f_t,t}(\bx_t),
\end{align*}
where~$\bx_t$ is the member of~$\{\bx^\prime_t,\bx^{\prime\prime}_t\}$ with larger posterior standard deviation.
\end{proof}

\begin{remark}
If the traced critical leaf additionally satisfies~$\mu_{f_t,t}(\bx^\prime_t)\le\mu_{f_t,t}(\bx^{\prime\prime}_t)$, the same calculation improves the factor~$4$ in~\eqref{eq:ucbinst} to~$2$. The unmodified min--max critical-leaf rule does not guarantee this ordering, so Lemma~\ref{lemma:ucbinst} uses the valid factor~$4$.
\end{remark}

\begin{remark}[Variance Bound for the EI Score]
\label{remark:einocumulative}
Let the posterior difference for a leaf be~$D\sim\mcl{N}(m,s^2)$. For~$s>0$, its EI score is
\[
\mbb{E}_t[D_+]=s\!\left(\nu\Phi(\nu)+\phi(\nu)\right),
\qquad \nu=m/s,
\]
where~$\Phi$ and~$\phi$ are the standard normal cumulative distribution and density functions.
If~$m>0$ and~$s\to0$, then~$\mbb{E}_t[[D]_+]\to m$ even if the marginal posterior standard deviations also tend to zero. The minimum gate can select a leaf with positive posterior difference mean. Thus, the UCB argument relating the selected score to its marginal uncertainty supplies no cumulative EI bound.
\end{remark}

\begin{proof}

Assume the event in~\eqref{eq:confevent} holds. Lemma~\ref{lemma:ucbinst} gives
\begin{align}
\forall t\in\{1,\ldots,T\},\quad
\optimeasurefalse{\predieq}_{\ucb,t}(\estipar_t, \mcl{P}^*)
&\le 4\beta_t^{1/2}\sigma_{f_t,t}(\bx_t).
\label{eq:aux142}
\end{align}

Let~$\mcl{T}_f \triangleq \{t \in \{1,\ldots,T\}\mid f_t = f\}$ denote the set of time indices where~$f_t = f$.
Using~\eqref{eq:aux142}, the monotonicity of~$\beta_t$, and the Cauchy--Schwarz inequality,

\begin{align*}
\sum_{t=1}^T \optimeasurefalse{\predieq}_{\ucb,t}(\estipar_t, \mcl{P}^*)
&\le4\beta_T^{1/2}
\sum_{f\in\mcl{F}}\sum_{t\in\mcl{T}_f}\sigma_{f,t}(\bx_t)\\
&\le4\beta_T^{1/2}
\sum_{f\in\mcl{F}}
\sqrt{|\mcl{T}_f|\sum_{t\in\mcl{T}_f}\sigma_{f,t}^2(\bx_t)}.
\end{align*}

For an objective with~$n_f\triangleq|\mcl{T}_f|>0$, write its first-query times as~$t_{f,1}<\cdots<t_{f,n_f}$ and set~$\bx_{f,j}\triangleq\bx_{t_{f,j}}$. Objectives with~$n_f=0$ contribute zero to the preceding sum. Let~$\widetilde{\sigma}_{f,j-1}^2(\bx)$ be the posterior variance obtained by conditioning only on the preceding first-query observations~$\{(f,\bx_{f,i})\}_{i<j}$. The actual posterior also conditions on any additional observations of~$f$ collected in earlier batches, so variance monotonicity gives
\[
\sigma_{f,t_{f,j}}^2(\bx_{f,j})
\le\widetilde{\sigma}_{f,j-1}^2(\bx_{f,j}).
\]
The sequential mutual-information identity and the definition of~$\gamma_{f,|\mcl{T}_f|}$ give
\[
\frac{1}{2}\sum_{j=1}^{n_f}
\log\!\left(1+\sigma_n^{-2}\widetilde{\sigma}_{f,j-1}^2(\bx_{f,j})\right)
\le\gamma_{f,|\mcl{T}_f|}.
\]
Every posterior variance is at most~$v_{\rm max}$. For~$v\in[0,v_{\rm max}]$,
\[
v\le
\frac{v_{\rm max}}{\log(1+v_{\rm max}\sigma_n^{-2})}
\log(1+\sigma_n^{-2}v).
\]
Consequently,
\[
\sum_{t\in\mcl{T}_f}\sigma_{f,t}^2(\bx_t)
\le
\frac{2v_{\rm max}}{\log(1+v_{\rm max}\sigma_n^{-2})}
\gamma_{f,|\mcl{T}_f|}
=\frac{C_k}{4}\gamma_{f,|\mcl{T}_f|}.
\]
Substitution into the preceding bound and a second application of Cauchy--Schwarz yield
\begin{align*}
\sum_{t=1}^T \optimeasurefalse{\predieq}_{\ucb,t}(\estipar_t,\mcl{P}^*)
&\le2\beta_T^{1/2}
\sum_{f\in\mcl{F}}\sqrt{|\mcl{T}_f|C_k\gamma_{f,|\mcl{T}_f|}}\\
&\le2\beta_T^{1/2}
\sqrt{\left(\sum_{f\in\mcl{F}}|\mcl{T}_f|\right)
\left(\sum_{f\in\mcl{F}}C_k\gamma_{f,|\mcl{T}_f|}\right)}\\
&\le2\beta_T^{1/2}\sqrt{T|\mcl{F}|C_k\gamma_T}.
\end{align*}

\end{proof}

\section{Confidence-Box Acquisition Functions}
\label{app:relatedwork}

Confidence-box acquisitions select designs using different characteristics of the boxes. $\epsilon$-PAL uses the box diagonal within the set of remaining candidates~\citep{zuluaga16}. The USeMO algorithm uses the uncertainty-box volume within a candidate set obtained by optimizing inexpensive objective surrogates~\citep{belakaria2020uncertainty}. For objectives defined by risk measures, \citet{inatsu2024bounding} select a candidate by maximizing the minimum directed distance from its upper confidence bound to the frontier formed by lower confidence bounds. Their comparison includes expected hypervolume improvement~\citep{emmerich2008computation}, ParEGO~\citep{knowles2006parego}, and \emph{Pareto-frontier entropy search}~(PFES)~\citep{suzuki2020multi}. Section~\ref{sec:experiment} applies an adaptation of the maximin rule to pointwise objectives.

Our acquisition scores the conditions for correctness of the current Pareto-set recommendation. The logic requires that every selected design be nondominated and that the selected set dominate the excluded designs. The two-sided additive error in Appendix~\ref{app:perform} measures the extent to which each condition fails. On the confidence event and under Assumption~\ref{assumption:noties}, the confidence-bound score upper-bounds this error.

\section{Derivation of the Two-Sided Additive Error}
\label{app:perform}

For~$a\in\mbb{R}$, write~$[a]_+=\max\{0,a\}$. Propagating
$\optimeasurefalse{\predilt}_\star(f,\bx,\bx')=[f(\bx)-f(\bx')]_+$
through the two branches of the VY-tree gives
\[
\begin{aligned}
E_{\mathrm{fp}}(\estipar)
&=\max_{\bx\in\estipar}\max_{\bx'\in\mcl{X}\setminus\{\bx\}}
\min_{f\in\mcl{F}}[f(\bx')-f(\bx)]_+,\\
E_{\mathrm{cov}}(\estipar)
&=\max_{\bx\in\mcl{X}\setminus\estipar}\min_{\bx'\in\estipar}
\max_{f\in\mcl{F}}[f(\bx)-f(\bx')]_+,
\end{aligned}
\]
and~$\optimeasurefalse{\predieq}_\star(\estipar,\mcl{P}^*)=
\max\{E_{\mathrm{fp}}(\estipar),E_{\mathrm{cov}}(\estipar)\}$.
The first term penalizes false-positive inputs:~$E_{\mathrm{fp}}(\estipar)\le\epsilon$
if and only if, for every selected~$\bx$ and every competitor~$\bx'$, at least
one objective satisfies~$f(\bx')\le f(\bx)+\epsilon$. The second term measures
coverage:~$E_{\mathrm{cov}}(\estipar)\le\epsilon$ if and only if every excluded
input~$\bx$ has a selected representative~$\bx'$ satisfying
$f(\bx)\le f(\bx')+\epsilon$ for every objective.

\begin{proof}[Proof of Lemma~\ref{lemma:perform}]
Applying the maximum and minimum gates in Lemma~\ref{lemma:forwardregret} gives the displayed expression. Since~$\epsilon\ge0$, the result is at most~$\epsilon$ exactly when both displayed coordinatewise conditions hold. At~$\epsilon=0$, the first condition gives~$\estipar\subseteq\mcl{P}^*$. Under Assumption~\ref{assumption:noties}, an excluded input and its selected representative are distinct, so weak coverage implies strict componentwise dominance. By~\eqref{eq:supset}, the coverage condition then gives~$\estipar\supseteq\mcl{P}^*$. Conversely, if~$\estipar=\mcl{P}^*$, both conditions follow from~\eqref{eq:supset}. Appendix~\ref{app:equality} characterizes zero error when ties are allowed.
\end{proof}

\section{Supplementary Metrics and Experimental Settings}
\label{app:experiments}

\begin{figure}[h!]
\centering
\begin{tabular}{@{}c@{}c@{}c@{}c@{}c@{}}
\multicolumn{5}{c}{\includegraphics[height=0.03\textwidth]{img/legend-horizontal.pdf}}
\\
\includegraphics[height=0.18\textwidth]{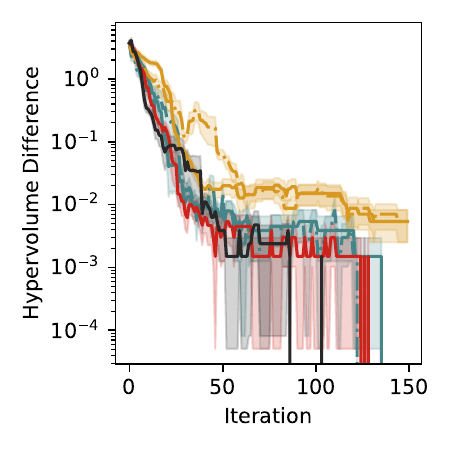}
&
\includegraphics[height=0.18\textwidth]{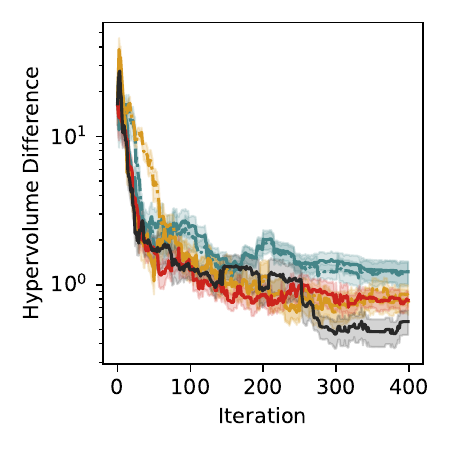}
&
\includegraphics[height=0.18\textwidth]{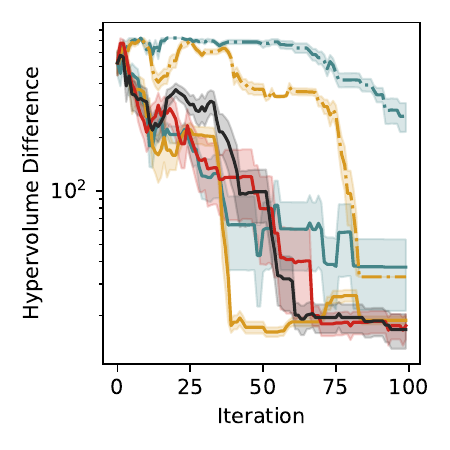}
&
\includegraphics[height=0.18\textwidth]{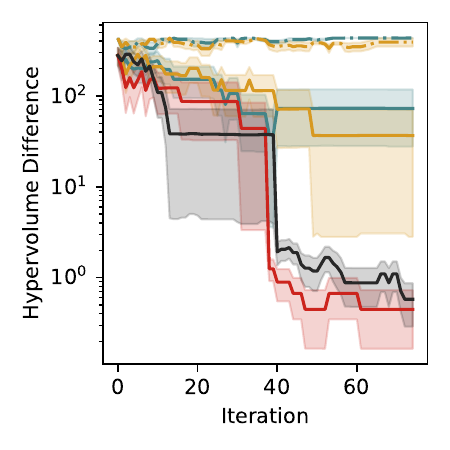}
&
\includegraphics[height=0.18\textwidth]{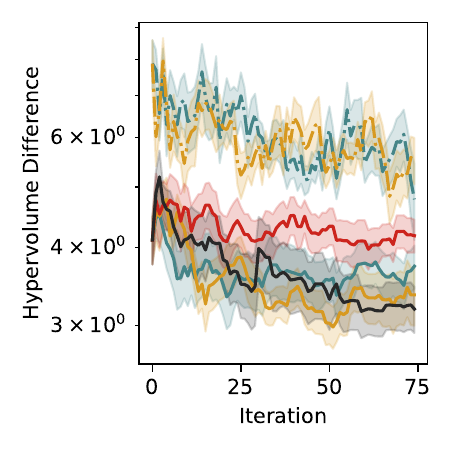}
\\
(a) GP-$2$-$0.1$
&
(b) GP-$5$-$0.3$
&
(c) Hatch
&
(d) Beam
&
(e) Vehicle
\end{tabular}
\caption{Mean hypervolume difference with one standard-error estimate on either side. The display uses the same index ranges and repetitions as Figure~\ref{fig:experimentresult}. A zero difference has no finite coordinate on the logarithmic axis.}
\label{fig:hypervolumemetric}
\end{figure}

\paragraph{Hypervolume Difference}
Figure~\ref{fig:hypervolumemetric} reports the reference Pareto set's hypervolume minus the estimated set's hypervolume. Both use true objective vectors in the scales of Section~\ref{sec:experiment} and the reference point $(\min_{\bx\in\mcl{X}} f(\bx))_{f\in\mcl{F}}$. A set containing the reference front has the same hypervolume as the reference front even if it also contains dominated points.

\begin{figure}[h!]
\centering
\begin{tabular}{@{}cc@{}}
\multicolumn{2}{c}{\includegraphics[height=0.03\textwidth]{img/legend-horizontal.pdf}}
\\
\includegraphics[height=0.18\textwidth,trim=23bp 0 0 0,clip]{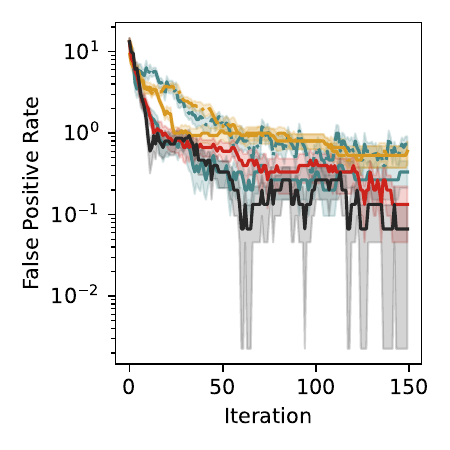}
&
\includegraphics[height=0.18\textwidth,trim=23bp 0 0 0,clip]{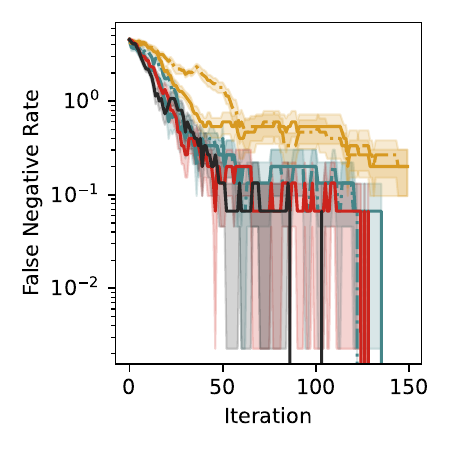}
\\
(a) False-positive count
&
(b) False-negative count
\end{tabular}
\caption{Mean false-positive and false-negative counts across the 15 GP-$2$-$0.1$ runs, with bands calculated as in Figure~\ref{fig:experimentresult}. Zero counts have no finite coordinate on the logarithmic axes.}
\label{fig:falseposneg}
\end{figure}

\paragraph{Classification Counts}
Figure~\ref{fig:falseposneg} reports the numbers of selected points outside the reference Pareto set and of reference Pareto points missing from the selection. At the last displayed index of GP-$2$-$0.1$, the OPL-CB recommendation contained every reference Pareto point in all 15 runs. One run also selected a point outside that set, yielding a mean false-positive count of $1/15$. The hypervolume difference was zero in all 15 runs.

\paragraph{Experimental Settings}
The experiments used an AMD Ryzen 7 6800HS processor with 16 GB of RAM. The total initial scalar observations for GP-$2$-$0.1$, GP-$5$-$0.3$, Hatch, Beam, and Vehicle were $6$, $15$, $6$, $30$, and $9$, respectively. The runs completed $150$, $400$, $100$, $100$, and $100$ acquisition rounds. The reported estimates are evaluated before the query in each round. The first reported point uses the initial observations, and the next reported point uses one additional observation per objective. The half-width of the empirical confidence interval at round~$t$ is $2\log(|\mcl{X}|(t+1)^2/0.6)\sigma_{f,t}(\bx)/c$, with divisors $c=14,14,4,1,1$ in the same task order.

The engineering hyperparameter fits use 100 gradient steps and the priors $\operatorname{Gamma}(2,2)$ on length scales and $\operatorname{Gamma}(2,0.15)$ on output scale, with a fixed observation-noise parameter. Initial designs use seed~$1000r+i$ for zero-based repetition~$r$ and objective index~$i$. Bands in Figures~\ref{fig:experimentresult}, \ref{fig:hypervolumemetric}, and~\ref{fig:falseposneg} use the standard deviation across the $n$ runs computed with denominator $n$, divided by $\sqrt{n}$. We compute hypervolume with PyGMO.

\section{Confidence-Bound Acquisition for Level Set Estimation}
\label{app:lse}

\citet{gotovos2013active} classify each input in a finite domain~$\mcl{X}$ into the superlevel set $H=\{\bx\in\mcl{X}:f(\bx)>h\}$ or sublevel set $L=\{\bx\in\mcl{X}:f(\bx)\le h\}$ for a known threshold~$h\in\mbb{R}$. Write~$\prediclass(\bx,C)\triangleq\mbbm{1}_{\bx\in C}$ for membership in~$C\in\{L,H\}$. A proposed classification~$g:\mcl{X}\to\{L,H\}$ is correct if
\[
\prediacc(g)\triangleq\bigwedge_{\bx\in\mcl{X}}\prediclass(\bx,g(\bx))
\]
is true. The conjunction aggregates the verification scores by a maximum, as in Lemma~\ref{lemma:forwardregret}.

Let~$Q_t(\bx)$ be the current symmetric GP confidence interval and let~$C_t(\bx)=\bigcap_{i=1}^t Q_i(\bx)=[a_t(\bx),b_t(\bx)]$ be its running intersection. On the event that~$f(\bx)\in C_t(\bx)$, the worst-case additive errors for assigning~$\bx$ to~$L$ and~$H$ are
\[
W_t(\bx,L)=[b_t(\bx)-h]_+,
\qquad
W_t(\bx,H)=[h-a_t(\bx)]_+,
\]
where~$[z]_+=\max\{0,z\}$. Exact membership in~$L$ is certified when~$b_t(\bx)\le h$, and membership in~$H$ is certified when~$a_t(\bx)>h$. The distinction at equality matters. If~$a_t(\bx)=h<b_t(\bx)$, the additive error for assigning~$H$ is zero even though exact membership in~$H$ remains uncertified.

For a point whose confidence region crosses or touches the threshold, choosing the class with the smaller additive error gives the ambiguity used by~\citet{gotovos2013active}. With~$\mcl{U}_t$ their set of unclassified inputs, the largest such ambiguity is
\begin{equation}
\max_{\bx\in\mcl{U}_t}\min_{C\in\{L,H\}} W_t(\bx,C)
=\max_{\bx\in\mcl{U}_t}\min\{b_t(\bx)-h,\ h-a_t(\bx)\} .
\label{eq:lseaux}
\end{equation}
Their algorithm selects an input attaining this maximum after applying its tolerance-based classification rules. If a tentative label is needed, minimizing~$W_t$ for each input assigns~$L$ when the interval midpoint is at most~$h$ and~$H$ otherwise, with ties assigned to~$L$. The midpoint of~$C_t(\bx)$ can differ from the current posterior mean because intersecting previous intervals can make its endpoints asymmetric about that mean.

Expected improvement gives another pair of additive scores from the current posterior,
\[
\mbb{E}_t[(f(\bx)-h)_+] \quad\text{for }L,
\qquad
\mbb{E}_t[(h-f(\bx))_+] \quad\text{for }H.
\]
The two scores measure expected violation of the corresponding threshold condition.

\section{Pareto-Set Verification under an Unknown Constraint}
\label{app:cmobo}

For the unknown constraint~$c(\bx)<0$, a design belongs to the feasible Pareto set if it is feasible and no other feasible design strictly dominates it. Under the dominance convention in Section~\ref{sec:mobo}, the target is
\[
\mcl{P}_c^*=\left\{\bx\in\mcl{X}\ \middle|\
c(\bx)<0\ \wedge\
\forall\bx'\in\mcl{X}\setminus\{\bx\},\
\big(c(\bx')\ge0\ \vee\ \bfu(\bx')\nsucc\bfu(\bx)\big)
\right\}.
\]
To verify a candidate set, require for each input that its membership in the candidate agrees with the predicate in braces. The comparison subtrees of Figure~\ref{fig:moboregrettree} supply the dominance scores under their stated assumptions. The additional feasibility literals can use the signed threshold scores in Appendix~\ref{app:leafregret}, with threshold zero. The same predicate applies if~$c$ is an additional black-box function or represents a threshold on an existing objective.




\end{document}